\documentclass[preprint,10pt,authoryear]{elsarticle}
\usepackage{geometry}
\usepackage{amsmath,amssymb,amsfonts}
\usepackage{booktabs}
\usepackage{graphicx}
\usepackage{url}
\usepackage{lmodern}
\usepackage{microtype}
\usepackage{xspace}
\usepackage{tikz}
\usepackage{array}
\usepackage{multirow}
\usepackage{makecell}

\usepackage{tabularx}
\usepackage{adjustbox}

\usepackage{algpseudocode}

\usepackage{xcolor}
\usepackage{placeins}
\newif\ifshowrevisions
\showrevisionsfalse
\newcommand{\revon}{\ifshowrevisions\color{blue}\fi}
\DeclareRobustCommand{\rev}[1]{{\revon#1}}
\newcommand{\HalfTimeGap}{+0.002}

\usepackage{textcomp}
\usetikzlibrary{arrows.meta,positioning,fit,backgrounds,calc}
\makeatletter
\newcounter{algorithm}
\renewcommand{\thealgorithm}{\arabic{algorithm}}
\def\fps@algorithm{tbp}
\def\ftype@algorithm{4}
\def\ext@algorithm{loa}
\def\fnum@algorithm{Algorithm~\thealgorithm}
\newenvironment{algorithm}{\@float{algorithm}}{\end@float}
\makeatother
\newcommand{\AblSeeds}{3\xspace}
\newcommand{\AlphaDesc}{95\xspace}
\newcommand{\AlphaJoint}{99.444\xspace}
\newcommand{\AlphaKey}{99.17\xspace}
\newcommand{\Anchor}{0.3\xspace}
\newcommand{\ArrivalMin}{60\xspace}

\newcommand{\AttTwoSeedOneA}{+0.106\xspace}

\newcommand{\AuditBranchesOne}{29\xspace}
\newcommand{\AuditBranchesZero}{8\xspace}
\newcommand{\AuditCf}{5\xspace}
\newcommand{\AuditCfDecisions}{92\xspace}
\newcommand{\AuditLabelsOne}{5\xspace}
\newcommand{\AuditLabelsZero}{2\xspace}

\newcommand{\AvionicsW}{20\xspace}

\newcommand{\BootDraws}{4000\xspace}

\newcommand{\BrGrpBurstD}{\ensuremath{-}0.044\xspace}
\newcommand{\BrGrpSteadyD}{\ensuremath{-}0.055\xspace}
\newcommand{\BrOrBurstD}{\ensuremath{-}0.037\xspace}
\newcommand{\BrOrSteadyD}{\ensuremath{-}0.055\xspace}
\newcommand{\BrThrBurstD}{\ensuremath{-}0.042\xspace}
\newcommand{\BrThrSteadyD}{\ensuremath{-}0.038\xspace}
\newcommand{\BudgetWh}{406\xspace}
\newcommand{\BurstHi}{1.5\xspace}
\newcommand{\BurstLo}{0.5\xspace}
\newcommand{\BurstMin}{10\xspace}
\newcommand{\BurstPeakFull}{12\xspace}
\newcommand{\BurstPeakGrp}{13\xspace}
\newcommand{\BurstPeakOr}{16\xspace}

\newcommand{\CeilingM}{120\xspace}

\newcommand{\CfGuarded}{1331\xspace}
\newcommand{\CfWouldWait}{0.2\xspace}
\newcommand{\CfWouldWaitN}{3\xspace}
\newcommand{\ClimbMs}{3.0\xspace}

\newcommand{\CntBranchPer}{5.6\xspace}
\newcommand{\CntBranchZero}{134{,}354\xspace}

\newcommand{\CntDecZero}{199{,}464\xspace}
\newcommand{\CntEpAll}{10{,}556\xspace}

\newcommand{\CntEpZero}{2520\xspace}

\newcommand{\CntLabZero}{24{,}071\xspace}
\newcommand{\CntMultiZero}{198{,}897\xspace}
\newcommand{\CntShareZero}{12.1\xspace}
\newcommand{\CoreEpisodes}{100\xspace}

\newcommand{\CostFullA}{0.874\xspace}
\newcommand{\CostFullB}{0.822\xspace}
\newcommand{\CostFullC}{0.846\xspace}
\newcommand{\CostGrpA}{0.900\xspace}
\newcommand{\CostGrpB}{0.861\xspace}
\newcommand{\CostGrpC}{0.917\xspace}

\newcommand{\CostThrA}{0.909\xspace}
\newcommand{\CostThrB}{0.857\xspace}
\newcommand{\CostThrC}{0.914\xspace}

\newcommand{\CpuName}{Intel Core i9-12900H\xspace}
\newcommand{\Cruise}{12\xspace}
\newcommand{\CutoffMin}{180\xspace}
\newcommand{\DFBAvionics}{12\xspace}
\newcommand{\DFBClimb}{1.7\xspace}
\newcommand{\DFBDesc}{3.6\xspace}
\newcommand{\DFBDescMeas}{3.7\xspace}
\newcommand{\DFBMape}{2.2\xspace}
\newcommand{\DFBMax}{6.6\xspace}
\newcommand{\DFBPoints}{15\xspace}

\newcommand{\DecPerEpOr}{33\xspace}

\newcommand{\DescentMs}{1.5\xspace}

\newcommand{\DistDecHi}{34\xspace}
\newcommand{\DistDecLo}{118\xspace}
\newcommand{\DistDtFullHi}{0.42\xspace}
\newcommand{\DistDtFullLo}{0.27\xspace}
\newcommand{\DistDtOrHi}{75\xspace}
\newcommand{\DistDtOrLo}{44\xspace}
\newcommand{\DistDtOrRatio}{107\xspace}
\newcommand{\DistDtSimpleHi}{0.30\xspace}
\newcommand{\DistLatHi}{12.2\xspace}
\newcommand{\DistLatLo}{3.1\xspace}
\newcommand{\DistOrSolverShare}{99.9\xspace}

\newcommand{\DistPNFBelowThr}{21\xspace}
\newcommand{\DistPNFLowFullHi}{26\xspace}
\newcommand{\DistPNFLowFullLo}{23\xspace}
\newcommand{\DistPNFLowImmHi}{7\xspace}
\newcommand{\DistPNFLowThrLo}{38\xspace}

\newcommand{\DistPoints}{21\xspace}
\newcommand{\Districts}{2\,km$\times$2\,km\xspace}
\newcommand{\DragArea}{0.23\xspace}
\newcommand{\Drones}{4\xspace}
\newcommand{\DropAltM}{7\xspace}
\newcommand{\EncDim}{128\xspace}
\newcommand{\EncHeads}{4\xspace}
\newcommand{\EncLayers}{2\xspace}
\newcommand{\Entropy}{0.005\xspace}
\newcommand{\EpWinOrA}{83\xspace}
\newcommand{\EpWinOrB}{84\xspace}
\newcommand{\EpWinOrC}{85\xspace}
\newcommand{\EpWinThrA}{77\xspace}
\newcommand{\EpWinThrB}{87\xspace}
\newcommand{\EpWinThrC}{94\xspace}
\newcommand{\EpsOne}{5\xspace}
\newcommand{\EpsZero}{20\xspace}
\newcommand{\EvBudget}{60\xspace}

\newcommand{\EvMax}{5\xspace}
\newcommand{\EvMin}{0.5\xspace}

\newcommand{\FigOneSeed}{6000\xspace}

\newcommand{\FigThreeOrders}{57\xspace}
\newcommand{\FigThreeSeed}{6300\xspace}
\newcommand{\FitBatch}{256\xspace}
\newcommand{\FlatUnstable}{one\xspace}
\newcommand{\FleetMax}{12\xspace}
\newcommand{\FleetMin}{2\xspace}
\newcommand{\FoM}{0.60\xspace}
\newcommand{\FrameMass}{9.5\xspace}
\newcommand{\FramePayload}{5.5\xspace}
\newcommand{\FrameWh}{599.4\xspace}
\newcommand{\FullKTwo}{1.253\xspace}

\newcommand{\GradClip}{1\xspace}
\newcommand{\GridN}{2\text{--}6\xspace}
\newcommand{\GridS}{2.5\text{--}15\xspace}
\newcommand{\GridSize}{25\xspace}
\newcommand{\GrpN}{4\xspace}
\newcommand{\GrpSlackMin}{10\xspace}
\newcommand{\GuardArmBacklog}{89\xspace}
\newcommand{\GuardArmSlack}{35\xspace}
\newcommand{\GuardAtHi}{87\xspace}
\newcommand{\GuardBacklog}{12\xspace}
\newcommand{\GuardDecisions}{242{,}087\xspace}
\newcommand{\GuardGoShare}{23\xspace}
\newcommand{\GuardGoShareA}{0\xspace}
\newcommand{\GuardGoShareB}{8\xspace}
\newcommand{\GuardGoShareC}{50\xspace}
\newcommand{\GuardShare}{7.2\xspace}
\newcommand{\GuardShareA}{0.1\xspace}
\newcommand{\GuardShareB}{3.4\xspace}
\newcommand{\GuardShareC}{30.2\xspace}
\newcommand{\GuardSlackS}{120\xspace}
\newcommand{\Health}{95\xspace}
\newcommand{\HindCostA}{0.829\xspace}
\newcommand{\HindCostB}{0.787\xspace}
\newcommand{\HindCostC}{0.843\xspace}
\newcommand{\HindEpisodes}{20\xspace}
\newcommand{\HindFullA}{0.866\xspace}
\newcommand{\HindFullB}{0.823\xspace}
\newcommand{\HindFullC}{0.871\xspace}

\newcommand{\HindShareA}{51\xspace}
\newcommand{\HindShareB}{42\xspace}
\newcommand{\HindShareC}{75\xspace}
\newcommand{\HindThrA}{0.904\xspace}
\newcommand{\HindThrB}{0.850\xspace}
\newcommand{\HindThrC}{0.954\xspace}
\newcommand{\Horizon}{10\xspace}
\newcommand{\InterEpisodes}{30\xspace}
\newcommand{\InterFleet}{8\xspace}
\newcommand{\IntervalA}{5\xspace}
\newcommand{\IntervalB}{15\xspace}
\newcommand{\IntervalC}{30\xspace}

\newcommand{\KInduced}{1.15\xspace}
\newcommand{\KJointWorst}{\ensuremath{-}0.017\xspace}
\newcommand{\KMaxGain}{0.125\xspace}
\newcommand{\KMinGain}{0.026\xspace}

\newcommand{\KOneD}{\ensuremath{-}0.035\xspace}

\newcommand{\KWorstSeed}{\ensuremath{-}0.022\xspace}
\newcommand{\LatFull}{5.1\xspace}
\newcommand{\LatFullP}{17.6\xspace}

\newcommand{\LateAvoidable}{24\xspace}
\newcommand{\LateAvoidableShare}{1\xspace}

\newcommand{\LateFullC}{1.6\xspace}

\newcommand{\LateOrders}{2392\xspace}

\newcommand{\LateThrC}{3.5\xspace}

\newcommand{\LowSlackMin}{5\xspace}
\newcommand{\LrOne}{10^{\ensuremath{-}4}\xspace}
\newcommand{\LrZero}{3\times10^{\ensuremath{-}4}\xspace}

\newcommand{\MainSeeds}{5\xspace}
\newcommand{\MassHi}{1.2\xspace}
\newcommand{\MassLo}{0.2\xspace}
\newcommand{\MaxSpeed}{18\xspace}
\newcommand{\MaxStops}{6\xspace}

\newcommand{\MotorEff}{0.85\xspace}

\newcommand{\NCand}{8\xspace}
\newcommand{\NaBestHi}{0.851\xspace}
\newcommand{\NaRoundZeroHi}{0.918\xspace}
\newcommand{\NoAnchorAD}{+0.003\xspace}

\newcommand{\NoAnchorBD}{\ensuremath{-}0.002\xspace}

\newcommand{\NoAnchorCD}{\ensuremath{-}0.0002\xspace}

\newcommand{\NoRateMax}{0.006\xspace}

\newcommand{\NoSlackAD}{+0.004\xspace}

\newcommand{\NoSlackBD}{+0.020\xspace}

\newcommand{\NoSlackBurstD}{+0.019\xspace}

\newcommand{\NoSlackCD}{+0.048\xspace}

\newcommand{\NoWaitAD}{+0.106\xspace}

\newcommand{\NoWaitBD}{+0.018\xspace}

\newcommand{\NoWaitBurstD}{+0.015\xspace}

\newcommand{\NoWaitCD}{+0.001\xspace}
\newcommand{\NoWaitCHi}{+0.006\xspace}
\newcommand{\NoWaitCLo}{\ensuremath{-}0.003\xspace}

\newcommand{\NoWaitGrpCD}{\ensuremath{-}0.069\xspace}
\newcommand{\NoWaitKTwo}{1.275\xspace}
\newcommand{\NoWaitPts}{17\xspace}
\newcommand{\NoWaitThrAD}{+0.070\xspace}

\newcommand{\NoWaitThrBD}{\ensuremath{-}0.017\xspace}
\newcommand{\NoWaitThrCD}{\ensuremath{-}0.065\xspace}

\newcommand{\NormalDueMin}{60\xspace}
\newcommand{\NumpyVer}{2.5.4\xspace}
\newcommand{\OrCallS}{5.01\xspace}
\newcommand{\OrCalls}{12.2\xspace}

\newcommand{\OrPlanMin}{1.0\xspace}

\newcommand{\OrtoolsVer}{9.15\xspace}
\newcommand{\PKeep}{0.12\xspace}

\newcommand{\PadSlotS}{20\xspace}

\newcommand{\Pads}{2\xspace}
\newcommand{\PayloadGrid}{13\xspace}
\newcommand{\PickEpisodes}{100\xspace}
\newcommand{\PickFullHi}{0.864\xspace}
\newcommand{\PickFullLo}{0.843\xspace}
\newcommand{\PickHi}{2599\xspace}
\newcommand{\PickLo}{2500\xspace}

\newcommand{\PickRuleGrp}{0.891\xspace}
\newcommand{\PickRuleThr}{0.902\xspace}

\newcommand{\PlanMargin}{95\xspace}

\newcommand{\PointsDense}{400\xspace}
\newcommand{\PointsMixed}{400\xspace}
\newcommand{\PointsSparse}{400\xspace}

\newcommand{\PointsTestSparse}{160\xspace}

\newcommand{\PointsTrainSparse}{240\xspace}
\newcommand{\PpoBestGain}{0.005\xspace}
\newcommand{\PpoLastWorse}{11\xspace}
\newcommand{\PpoRuns}{12\xspace}

\newcommand{\ProtoCfWouldWait}{3\xspace}
\newcommand{\ProtoKMaxGain}{0.091\xspace}
\newcommand{\ProtoKMinGain}{0.029\xspace}
\newcommand{\ProtoNoAnchorHi}{0.065\xspace}
\newcommand{\ProtoNoAnchorLo}{0.025\xspace}
\newcommand{\ProtoPickedRoundZero}{3\xspace}
\newcommand{\ProtoWhDiffMid}{1.6\xspace}
\newcommand{\PyVer}{3.13.15\xspace}
\newcommand{\RateEpisodes}{300\xspace}
\newcommand{\RateHi}{1.5\xspace}
\newcommand{\RateLo}{0.5\xspace}
\newcommand{\RateMid}{1.0\xspace}
\newcommand{\RatePrior}{1\xspace}
\newcommand{\RateWindowMin}{10\xspace}

\newcommand{\RerunEqual}{300\xspace}
\newcommand{\RerunTotal}{300\xspace}
\newcommand{\Reserve}{25\xspace}

\newcommand{\RhEveryMin}{5\xspace}
\newcommand{\RhSolverS}{5\xspace}
\newcommand{\RotorR}{0.267\xspace}
\newcommand{\Rotors}{6\xspace}
\newcommand{\RoundGainMax}{0.013\xspace}
\newcommand{\RoundGainMin}{0.003\xspace}
\newcommand{\RoundNets}{7\xspace}
\newcommand{\Rounds}{6\xspace}
\newcommand{\RowsChecked}{29{,}700\xspace}

\newcommand{\RwBuiltDense}{37\xspace}
\newcommand{\RwBuiltMixed}{27\xspace}
\newcommand{\RwBuiltSparse}{11\xspace}
\newcommand{\RwClasses}{8\xspace}
\newcommand{\RwClearKm}{7.5\xspace}
\newcommand{\RwFactorFull}{1.15\xspace}

\newcommand{\RwFlyablePct}{34\xspace}
\newcommand{\RwHoverEmpty}{32\xspace}
\newcommand{\RwHoverLoadKg}{6\xspace}
\newcommand{\RwHoverLoaded}{16\xspace}
\newcommand{\RwHoverLoadedW}{2023\xspace}
\newcommand{\RwHoverW}{1011\xspace}
\newcommand{\RwLandingPct}{10\xspace}
\newcommand{\RwMassExp}{1.42\xspace}

\newcommand{\RwScaleZeroPct}{0.2\xspace}
\newcommand{\RwStation}{OEDF\xspace}
\newcommand{\RwTempHi}{34\xspace}
\newcommand{\RwTempLo}{24\xspace}
\newcommand{\RwTestFrom}{2023\xspace}
\newcommand{\RwTestTo}{2025\xspace}
\newcommand{\RwTrainFrom}{2016\xspace}
\newcommand{\RwTrainTo}{2022\xspace}
\newcommand{\RwWindHi}{5.1\xspace}
\newcommand{\RwWindLo}{2.6\xspace}
\newcommand{\SampAD}{+0.001\xspace}
\newcommand{\SampBD}{+0.0002\xspace}
\newcommand{\SampCD}{+0.001\xspace}
\newcommand{\Scale}{0.01\xspace}
\newcommand{\ScipyVer}{1.18.1\xspace}
\newcommand{\SensCpu}{Intel Core i9-12900H\xspace}
\newcommand{\SensEpisodes}{20\xspace}

\newcommand{\SensFullCompMax}{0.2\xspace}

\newcommand{\SensLoad}{0.5\xspace}

\newcommand{\SensOmenOrA}{0.900\xspace}
\newcommand{\SensOmenOrB}{0.892\xspace}
\newcommand{\SensOmenOrC}{0.933\xspace}
\newcommand{\SensOrCompMax}{398\xspace}
\newcommand{\SensOrCompMin}{30\xspace}

\newcommand{\SensOrFiveJA}{0.900\xspace}
\newcommand{\SensOrFiveJB}{0.895\xspace}
\newcommand{\SensOrFiveJC}{0.929\xspace}
\newcommand{\SensOrRatioMin}{152\xspace}

\newcommand{\SensOrThirtyJA}{0.900\xspace}
\newcommand{\SensOrThirtyJB}{0.896\xspace}
\newcommand{\SensOrThirtyJC}{0.921\xspace}
\newcommand{\SensRuleCompMax}{0.13\xspace}

\newcommand{\SensWaitOrEventA}{6.3\xspace}

\newcommand{\SensWaitOrFiveA}{11.7\xspace}

\newcommand{\SensWhOrEventA}{103.7\xspace}

\newcommand{\SensWhOrFiveA}{85.1\xspace}

\newcommand{\SepH}{30\xspace}
\newcommand{\SepV}{10\xspace}
\newcommand{\ServiceS}{20\xspace}
\newcommand{\ShearExp}{1/7\xspace}
\newcommand{\SpellCheaper}{81\xspace}
\newcommand{\SpellCount}{29{,}128\xspace}
\newcommand{\SpellMin}{5.5\xspace}
\newcommand{\SpellParcelsAfter}{2.5\xspace}
\newcommand{\SpellParcelsBefore}{1.4\xspace}
\newcommand{\SpellWhAfter}{82.8\xspace}
\newcommand{\SpellWhBefore}{110.0\xspace}
\newcommand{\StatesOne}{8000\xspace}
\newcommand{\StatesZero}{24{,}000\xspace}
\newcommand{\StepsOne}{400\xspace}
\newcommand{\StepsZero}{2500\xspace}

\newcommand{\SwapS}{180\xspace}
\newcommand{\SweepBetterGrp}{16\xspace}
\newcommand{\SweepBetterOr}{15\xspace}
\newcommand{\SweepBetterThr}{17\xspace}
\newcommand{\SweepPoints}{17\xspace}
\newcommand{\SweepRateHi}{1.75\xspace}
\newcommand{\SweepRateLo}{0.25\xspace}

\newcommand{\TakeoffAlt}{10\xspace}
\newcommand{\TakeoffMs}{1.5\xspace}

\newcommand{\ThrN}{5\xspace}
\newcommand{\ThrSlackMin}{7.5\xspace}
\newcommand{\TipSpeed}{90\xspace}
\newcommand{\TorchVer}{2.14.1\xspace}

\newcommand{\TrainHoursAll}{6.6\xspace}
\newcommand{\TrainStates}{72{,}923\xspace}
\newcommand{\TrainStatesHi}{73{,}088\xspace}
\newcommand{\TrainStatesLo}{72{,}540\xspace}
\newcommand{\TrigGrp}{8.8\xspace}
\newcommand{\TrigThr}{4.8\xspace}
\newcommand{\UrgentDueMin}{20\xspace}
\newcommand{\UrgentMaxPct}{60\xspace}
\newcommand{\UrgentMinPct}{0\xspace}
\newcommand{\UrgentShare}{30\xspace}
\newcommand{\UsableWh}{569\xspace}
\newcommand{\ValueCoef}{0.1\xspace}
\newcommand{\WLate}{2\xspace}
\newcommand{\WUnf}{10\xspace}
\newcommand{\WaitA}{30\xspace}
\newcommand{\WaitB}{60\xspace}

\newcommand{\WaitC}{120\xspace}
\newcommand{\WaitCutA}{4.4\xspace}
\newcommand{\WaitCutB}{1.8\xspace}
\newcommand{\WaitCutC}{1.3\xspace}

\newcommand{\WaitScaleMin}{60\xspace}

\newcommand{\WaitShareFullLowSlack}{6\xspace}

\newcommand{\WhDiffA}{5.2\xspace}

\newcommand{\WhLevelMid}{0.2\xspace}

\newcommand{\WhreqFullC}{63.1\xspace}

\newcommand{\WhreqOrC}{62.2\xspace}

\newcommand{\WhreqThrC}{64.1\xspace}

\xspaceaddexceptions{\,\%}

\begin{document}

\begin{frontmatter}

\journal{European Journal of Operational Research}

\title{Reinforcement Learning for Adaptive Dispatch Timing and Order Consolidation in Drone Delivery Fleets}

\author[kfupm1]{Ibrahim Althamary}
\author[kocaeli]{Yunes Alqudsi\corref{cor1}}
\ead{yunes.alqadasi@kocaeli.edu.tr}
\author[kfupm1,kfupm2]{Talal Alkharobi}
\author[kfupm3]{Gamil Ahmed}
\cortext[cor1]{Corresponding author.}

\affiliation[kfupm1]{organization={Interdisciplinary Research Center for Intelligent Secure Systems, King Fahd University of Petroleum and Minerals (KFUPM)},
  city={Dhahran}, postcode={31261}, country={Saudi Arabia}}
\affiliation[kocaeli]{organization={Aerospace Engineering Department, Faculty of Aeronautics and Astronautics, Kocaeli University},
  city={Kocaeli}, country={T\"urkiye}}
\affiliation[kfupm2]{organization={Department of Computer Engineering, KFUPM},
  city={Dhahran}, postcode={31261}, country={Saudi Arabia}}
\affiliation[kfupm3]{organization={Interdisciplinary Research Center for Smart Mobility and Logistics, KFUPM},
  city={Dhahran}, postcode={31261}, country={Saudi Arabia}}

\begin{abstract}
\rev{Immediate dispatch can shorten delivery times but limit opportunities to consolidate orders.} We \rev{model dispatch as a partially observed,} event-driven semi-Markov decision process. \rev{For each available drone, a hierarchical attention policy chooses whether to wait or dispatch and then selects a wait duration or a feasible trip. A safeguard disables waiting if a trip is feasible and either the backlog is large or deadline slack is low. During training, we replay all allowed actions at each sampled decision using identical future orders. We simulated \Drones{} DJI Matrice~600~Pro drones in three districts of Dammam, Saudi Arabia. We calibrated the energy model to two published hover durations and derived \RwClasses{} weather classes from airport observations. Episode cost combines energy use, delivery time, lateness, and unfinished orders. Across \RateEpisodes{} paired test episodes per arrival rate and \MainSeeds{} training seeds, mean cost was \KMinGain{} to \KMaxGain{} lower for the learned policy than for \IntervalA{}-minute batching and two tuned rules. All nine comparisons favored the learned policy under the Bonferroni-adjusted decision rule. All methods delivered every order in the core tests. At \RateLo{} orders/min, the learned policy used \WhDiffA\,Wh more per order than the threshold rule but reduced mean delivery time by \WaitCutA\,min. Removing the option to wait increased cost most at this rate. At \RateHi{} orders/min, we detected no cost difference when we removed that option. Rolling OR-Tools used less energy per order than the learned policy but had a higher mean episode cost at each core rate.}
\end{abstract}


\end{frontmatter}

\section{Introduction}
\rev{Drones can handle} time-sensitive last-mile \rev{deliveries}, but their operational value depends on dispatch decisions under uncertain demand~\citep{dorling2017,paul2025data}. When a drone becomes available, the operator must \rev{decide} whether to dispatch \rev{it} immediately or \rev{wait for} compatible orders. \rev{An immediate launch can shorten the delay for orders already in the queue. A brief wait may allow the drone to serve more orders on one trip. In our model, dispatch depends on payload capacity, battery reserve, pad availability, aircraft separation, and the time remaining before each order is due.}

\rev{Research on dynamic} delivery has \rev{examined how dispatchers anticipate} demand through dispatch-delay policies and \rev{scheduled dispatch waves}~\citep{voccia2019,klapp2018}. \rev{Other studies have examined} learning-based order assignment, hierarchical departure-and-routing decisions, and centralized proximal policy optimization (PPO) for dynamic unmanned aerial vehicle (UAV) fleets~\citep{ulmer2018,chen2022,li2025,wang2025}. \rev{In dynamic vehicle routing, both decision timing and the choice of available actions matter~\citep{soeffker2022stochastic,hildebrandt2023opportunities}. We focus on the decision facing an individual drone when it becomes available. The controller must choose how long to wait, if at all, and which orders to serve together. In the dispatch rules we evaluate, fixed intervals constrain departure times, while the threshold rule responds to backlog size and deadline slack. The grouping rule also accounts for trip energy. Our rolling-horizon implementation allows orders to accumulate between planning calls. These choices determine how our comparisons relate to earlier work on dynamic routing and assignment~\citep{chen2022,pillac2013}.}

This decision problem presents four challenges. \emph{First}, order releases, \rev{changes in} drone availability, and \rev{the end of a committed} wait trigger decisions \rev{at irregular times}~\citep{cordeiro2023deep}. \rev{A drone that commits to a wait remains unavailable for the selected duration. Actions therefore affect the system over time intervals of varying lengths. The episode objective normalizes energy and delay using quantities known only at the end of the episode, so the controller cannot compute the exact reward online at each step. \emph{Second}, the discrete action set varies with the backlog. The controller chooses among} a small set of \rev{wait durations and} a variable number of candidate trips whose sizes and compositions change at each decision epoch~\citep{hildebrandt2023opportunities}. \emph{Third}, the benefit of waiting depends on orders that have not yet arrived. The policy must infer \rev{the potential for} consolidation from demand history, even though the current arrival regime is unobserved under bursty demand. \emph{Fourth}, the policy must balance energy savings against hard feasibility constraints and soft deadlines while remaining stable during learning. High-variance updates based on noisy action values can lead to \rev{persistently excessive waiting in some} training runs.

\rev{We formulate} dispatch control as an event-driven semi-Markov decision process (SMDP) for a dynamic, stochastic, multi-trip capacitated routing problem. Orders become known only upon release. At each decision epoch, the controller \rev{chooses from the allowed actions, which can include waits} of fixed \rev{duration and} up to \rev{\NCand{}} feasible delivery trips. \rev{The learned policy and the dispatch rules use a common deterministic trip generator. Identical inputs yield identical candidates, although different decisions can produce different backlogs at later events.} The rolling-horizon OR-Tools baseline constructs its own routes.

The hierarchical policy uses attention to choose between waiting and dispatching. \rev{It then selects a wait duration or a delivery trip.} A deadline-aware guard disables waiting when \rev{a feasible trip exists and either} the backlog is large or deadline slack is low. During training, we replay each sampled decision for every \rev{allowed} action using the same subsequent order arrivals. The resulting counterfactual outcomes provide labels for approximate policy iteration. In the first round, a cross-entropy term encourages the policy to follow a tuned grouping rule. \rev{This term is intended} to stabilize early learning. \rev{The improvement guarantee of conservative policy iteration does not apply to this procedure.}

We test whether the learned policy improves the trade-off between energy use and service performance relative to fixed-interval dispatch and adaptive rules. These comparisons keep order arrivals, fleet resources, operating constraints, and \rev{the trip generation procedure} constant.

\rev{The study makes four contributions.}
\begin{itemize}
\item \textbf{Event-driven dispatch model.} We formulate dispatch timing and order consolidation as a semi-Markov decision process in which \rev{a drone can commit to waiting for} \WaitA, \WaitB{}, or \WaitC\,s. \rev{Waiting costs accrue} continuously in simulated time. \rev{The policy observes deadline slack. We decompose the episode cost into per-decision contributions from energy, time to delivery, lateness, and unfinished orders.}

\item \textbf{Hierarchical policy with an embedded deadline safeguard.} \rev{Our} attention-based policy separates the \rev{decision to wait or} dispatch from the \rev{subsequent} choice of a wait duration or \rev{a candidate trip. The policy applies the deadline safeguard directly by masking waiting actions.}

\item \textbf{Replay-based approximate policy iteration.} \rev{Because} order arrivals \rev{are exogenous, we can replay every allowed action at a sampled decision} against the same future orders. \rev{We fit the policy to the resulting counterfactual costs and use a tuned rule as an anchor in the first round. For each of the \MainSeeds{} training seeds, a later round had a lower mean cost than round~0 on the selection set. In an ablation study with \AblSeeds{} training seeds, we detected no difference in test cost attributable to the anchor.}

\item \rev{\textbf{Simulation with weather classes derived from airport data.} We calibrate the aircraft model to the published hover durations of the DJI Matrice~600~Pro and derive weather classes from airport observations. In three districts of Dammam, the learned policy has a lower mean episode cost than fixed-interval batching and both tuned rules at each core arrival rate. We also compare it descriptively with rolling OR-Tools.}
\end{itemize}

Section~\ref{sec:related} reviews the literature. Section~\ref{DEM} introduces the drone energy model, and Section~\ref{sec:problem} formulates the dispatch problem. Section~\ref{sec:method} describes the proposed method, and Section~\ref{sec:design} outlines the experimental design. Section~\ref{sec:results} presents and discusses the results. \rev{Section}~\ref{sec:conclusion} \rev{discusses the implications and limitations of the study.}

\section{Related Work}\label{sec:related}
In dynamic vehicle routing, requests become known over time, and dispatchers must decide which orders to serve before future demand is known~\citep{pillac2013}. Waiting at the depot can create opportunities to combine deliveries, but it also leaves less time to meet deadlines. \citet{voccia2019} use sampled demand scenarios to evaluate when waiting is beneficial. \citet{klapp2018} study scheduled dispatch waves, balancing travel costs against penalties for unserved requests. \rev{At an urban consolidation center, \citet{vanheeswijk2019} use approximate dynamic programming to estimate the downstream costs of departure times and batch compositions. In our setting, the controller makes a similar consolidation decision when an individual drone becomes available.} The controller selects a waiting duration or a feasible trip under battery, payload, and pad constraints. Because the time to the next decision can vary, we use a semi-Markov decision process~\citep{puterman2014markov}.

In mixed fleets, the dispatcher must also decide which delivery mode should serve each order. \citet{ulmer2018} use policy function approximation to assign same-day requests to drones or ground vehicles. \citet{chen2022} use deep Q-learning to \rev{decide whether to deliver by drone, deliver by ground vehicle, or decline} a request. \rev{\citet{li2025} separate the decisions about when a vehicle departs, which delivery mode to use, and how to construct the route.} For drone-only fleets, \citet{wang2025} use centralized proximal policy optimization for dynamic scheduling and report average delay, maximum delay, and the fraction of orders delayed. \rev{We use a departure-first hierarchy and report the time from order release to delivery separately from the fraction of orders delivered after their deadlines.} Once a drone is available, our policy chooses whether to wait or dispatch \rev{and} then selects a waiting duration or a group of orders to deliver.

\citet{murray2015} study coordinated truck--drone delivery, while \citet{dorling2017} model multi-trip drone routes with payload-dependent energy consumption. \citet{otto2018} survey optimization models for civilian drone operations. In learning-based routing, \citet{kool2019} use attention to construct routes one stop at a time. \rev{We study whether an available drone should} wait for \rev{more} orders or depart on a feasible trip. \rev{We compare policies under common battery, payload, and pad constraints, using the same procedure to generate candidate trips from each policy's backlog.} The rolling-horizon OR-Tools benchmark constructs its own routes.

Rollout methods evaluate a candidate action by simulating its consequences under a continuation policy~\citep{bertsekas1997,goodson2017}. Classification-based policy iteration uses these action comparisons to fit the next policy~\citep{lagoudakis2003,lazaric2016}. We exploit the exogeneity of order arrivals to replay every \rev{allowed} action at a sampled decision against the same subsequent orders. This use of a shared arrival stream follows the common-random-numbers principle for comparing simulated alternatives. Future orders enter the training labels only. At dispatch time, the policy observes only released orders. A cross-entropy term anchors the first training round to a tuned grouping rule. Conservative policy iteration~\citep{kakade2002} motivates this regularization, although its improvement guarantee does not extend to our update.

\section{Drone Energy Model}\label{DEM}
\label{sec:energy_model}
\rev{All methods use the same} energy model \rev{for trip planning and simulation. On each leg, the drone follows a path around mapped buildings at its assigned cruise altitude. Wind speed varies with altitude. The drone slows down and accelerates at each turn, and its mass decreases after each delivery. Empirical} models of \rev{quadrotor energy use distinguish} climb, descent, hover, and horizontal flight \rev{and assign} measured power \rev{levels to each phase}~\citep{di2016coverage}. \rev{Planners} for drone formations use \rev{the same division into phases}~\citep{ahmed2021sadca}. \rev{For the DJI Matrice~600~Pro, we estimate power in each phase from momentum theory and calibrate the model to two published hover durations.}

\emph{Power.} A drone of total mass $m$ (frame and payload) at airspeed $v_a$ and climb rate $v_c\ge 0$ draws the electrical power
\begin{equation}
\begin{split}
P={}&\frac{1}{\eta_m}\Bigl[\kappa P_i\,\lambda(v_a)+P_0\bigl(1+3v_a^2/V_{\mathrm{tip}}^2\bigr)\\
&+\tfrac12\rho\,C_DA\,v_a^3+m_0g\,v_c\Bigr]+P_{\mathrm{av}},
\end{split}
\label{eq:power}
\end{equation}
where $P_i=(mg)^{3/2}/\sqrt{2\rho A}$ is the ideal hover power of the \Rotors{} rotor \rev{disks} of radius \RotorR\,m (total area $A$), $\kappa=\KInduced$ \rev{is the induced-power factor}, and $\lambda(v_a)=\bigl(\sqrt{1+v_a^4/(4v_0^4)}-v_a^2/(2v_0^2)\bigr)^{1/2}$ \rev{describes the decrease in} induced power \rev{during} forward flight, \rev{where} $v_0=\sqrt{mg/(2\rho A)}$ \rev{is} the induced velocity in hover. \rev{Here $g$ denotes gravitational acceleration.} The \rev{baseline} profile power $P_0=P_i(m_0)\,(1/\mathrm{FM}-\kappa)$ is set by the figure of merit $\mathrm{FM}=\FoM$ at the empty mass $m_0$. \rev{The profile power term increases} with airspeed relative to the \rev{blade} tip speed $V_{\mathrm{tip}}=\TipSpeed$\,m/s. The body drag area is $C_DA=\DragArea$\,m$^2$, the \rev{combined efficiency of the} motor and controller is $\eta_m=\MotorEff$, and the avionics draw $P_{\mathrm{av}}=\AvionicsW$\,W. \rev{We calculate air density $\rho$ from the standard atmosphere using the flight altitude and the temperature of the weather class assigned to the episode.}

\emph{Calibration to the datasheet.} With six TB47S \rev{battery} packs (\FrameWh\,Wh \rev{in total}), the aircraft \rev{can hover for} \RwHoverEmpty\,min without \rev{a} payload and \rev{for} \RwHoverLoaded\,min with \rev{a payload of} \RwHoverLoadKg\,kg. \rev{The published durations assume still air} at 10\,m above sea level and \RwLandingPct\,\% battery \rev{charge remaining at landing}~\citep{dji2017m600pro}. These \rev{durations imply hover power levels of} $P_h(m_0)=\RwHoverW$\,W and $P_h(m_0+\RwHoverLoadKg\,\mathrm{kg})=\RwHoverLoadedW$\,W. \rev{The} power law $P_h(m)=P_h(m_0)\,(m/m_0)^{\alpha}$ \rev{passes} through both \rev{points} with $\alpha=\RwMassExp$. \rev{We scale the modeled} power by \rev{the ratio of calibrated to unscaled hover power at mass $m$ and add the power required to} lift the payload \rev{during climbs, giving}
\begin{equation}
P_{\mathrm{cal}}=f(m)\,P+\frac{(m-m_0)\,g\,v_c}{\eta_m},\qquad f(m)=\frac{P_h(m)}{P(m,0,0)},
\label{eq:calibrated}
\end{equation}
where $P(m,0,0)$ is \rev{the power given by} Eq.~\eqref{eq:power} in hover at 10\,m in still air. \rev{Under the calibration conditions, the unscaled hover power without a payload differs from the value inferred from the datasheet by \RwScaleZeroPct\,\% or less. At the operational payload limit of \FramePayload\,kg, the fitted power law interpolates between the two calibration points and gives $f=\RwFactorFull$. We apply this factor to the first term of Eq.}~\eqref{eq:calibrated} \rev{in forward flight and during climbs. Fitting two parameters to two endurance measurements provides no independent validation of flight energy.}

\emph{Flight phases.} \rev{The drone} takes off vertically to \TakeoffAlt\,m at \TakeoffMs\,m/s and \rev{then} climbs at \ClimbMs\,m/s to the cruise \rev{altitude of the} first leg. \rev{On each straight segment, the target ground speed is \Cruise\,m/s. We calculate airspeed} $v_a$ from the wind triangle. \rev{Each episode uses one weather} class (Section~\ref{sec:design}). \rev{Wind direction is fixed, and wind speed at altitude $z$ in meters equals the speed at 10\,m multiplied by $(z/10)^{\ShearExp}$. If the required airspeed exceeds \MaxSpeed\,m/s, the drone reduces its ground speed.}

\rev{After each turn, the energy required to accelerate is the gain in kinetic energy of the drone and its payload divided by $\eta_m$. Braking recovers no energy.} At each stop, the drone descends to \DropAltM\,m at \DescentMs\,m/s, hovers for \rev{\ServiceS\,s to release the parcel}, and climbs to the \rev{cruise altitude of the next leg. At} the depot, it \rev{follows} the autopilot's landing profile. \rev{We model vertical flight} in still air and \rev{assign} hover power \rev{to descent. Trip energy is the sum of the energy used in each phase at the payload carried during that phase. It thus depends on the delivery sequence. We tabulate leg energies at \PayloadGrid{} payload levels and interpolate linearly between them.}

\rev{\emph{Battery and feasibility.} At \Health\,\% battery health, the \FrameWh\,Wh battery system provides $E_{\mathrm{use}}=\UsableWh$\,Wh of usable energy across all modeled temperatures (\RwTempLo{}--\RwTempHi\,$^\circ$C).} A \rev{drone} must land with at least \Reserve\,\% of $E_{\mathrm{use}}$ \rev{remaining, so a trip may consume at most} $(1-\Reserve\,\%)\,E_{\mathrm{use}}$. \rev{Both the} candidate generator and the OR-Tools planner \rev{allow} a further margin \rev{for differences between tabulated and simulated flight energy. They limit the tabulated trip energy to} \PlanMargin\,\% of \rev{the amount available after the reserve, or approximately}
\[\revon 
\PlanMargin\,\%\times(1-\Reserve\,\%)\times\Health\,\%\times\FrameWh\,\mathrm{Wh}\simeq\BudgetWh\,\mathrm{Wh}.
\]
\rev{The simulator assumes that the weather class is known at the start of each episode and remains fixed throughout it. The model excludes forecast errors, gusts, and variation among battery packs.}

\emph{\rev{Comparison with measurements}.} \rev{We fitted Eq.}~\eqref{eq:power} to the measured power curve of an IRIS quadrotor~\citep{di2016coverage}, \rev{allowing} the figure of merit and drag area \rev{to vary and fixing the avionics load at} \DFBAvionics\,W. \rev{Across the \DFBPoints{} constant-speed measurements, the mean absolute percentage error was \DFBMape\,\%, and the maximum was \DFBMax\,\%. Predicted climb and descent power differed from the measured values by \DFBClimb\,\% and \DFBDesc\,\%, respectively. Measured} descent power \rev{was} \DFBDescMeas\,\% below hover \rev{power. The model assumes equal power in these phases. Equation}~\eqref{eq:calibrated} \rev{increases the power estimate for} loaded flight. \rev{Because consolidated deliveries carry heavier loads, this adjustment affects their modeled energy advantage. The IRIS comparison concerns a different aircraft and cannot establish the accuracy of the Matrice model in flight.}

\section{Problem Formulation}
\label{sec:problem}

\rev{We consider a homogeneous fleet operating from one depot under uncertain demand. The simulator tracks aircraft movements and resource reservations. The dispatch policy observes only part of that state.}

\subsection{\rev{Arrivals and deadlines}}
\rev{Orders arrive at a single depot according to a Poisson process with rate $\lambda$ over a period of \ArrivalMin\,min. The takeoff cutoff is \CutoffMin\,min. Trips that depart by this time continue} to completion, and \rev{their} orders count as delivered at \rev{the actual} drop times. \rev{Orders still awaiting dispatch at the cutoff count as unfinished. We draw each delivery location uniformly from the eligible points in the district and each parcel mass from $\mathcal U(\MassLo,\MassHi)$\,kg.} An order is urgent with probability \UrgentShare\,\% and is then due \UrgentDueMin\,min after release. \rev{Other} orders are due after \NormalDueMin\,min. \rev{Deadlines} are soft. Under bursty demand, the rate alternates between \BurstLo{} and \BurstHi{} times its mean in \rev{successive \BurstMin{}-minute} periods. \rev{For each combination of district, arrival rate, and episode seed, all methods receive the same orders. Across rates, we rescale a common unit-rate arrival stream and reuse attributes by order index. The number of orders released within the \ArrivalMin-minute window can therefore differ across rates.}

\subsection{Fleet and trip feasibility}
The fleet comprises \Drones{} identical DJI Matrice~600~Pro hexacopters~\citep{dji2017m600pro}. Each drone has a mass of \FrameMass\,kg (including its six packs), a payload capacity of \FramePayload\,kg, a battery capacity of \FrameWh\,Wh, and a cruise speed of \Cruise\,m/s. \rev{Each trip is limited to \MaxStops{} parcels and must satisfy the payload limit. The drone} must retain \rev{at least} \Reserve\,\% of \rev{its} usable battery energy upon landing. \rev{At each stop, the drone hovers at \DropAltM\,m for \ServiceS\,s to release the parcel. A} battery swap \rev{takes} \SwapS\,s after landing. The depot has \Pads{} pads, each reserved for \PadSlotS\,s during \rev{takeoff} or landing. \rev{The planned paths avoid buildings and follow fixed cruise layers below the assumed ceiling of \CeilingM\,m. During validation and testing, drones must} maintain at least \SepH\,m \rev{of horizontal separation} or \SepV\,m \rev{of} vertical separation. \rev{A drone remains on the ground until its route satisfies this constraint. Training uses tabulated flight times without these holds. The planner uses interpolated leg energies, and the simulator evaluates dispatched trips with the load-dependent model in Section}~\ref{sec:energy_model}.

\subsection{Event-driven SMDP}\label{sec:mdp}
A decision epoch $t_k$ occurs when an order is released, a drone becomes ready, or a committed wait ends. At epoch $k$, one free drone $i_k$ is selected. \rev{If several drones are free, the controller processes them in order of readiness. Each decision uses} the backlog left by \rev{the} preceding decisions. No decision is required when the backlog is empty.

\rev{\emph{Simulator state and policy observation.} Let $X_k$ denote the full simulator state at decision epoch $k$. The simulator evolves as an event-driven SMDP. The policy receives a partial observation $s_k$ together with the candidate features and action mask described in Section}~\ref{sec:method}. \rev{The observation} is
\begin{equation}\label{eq:state}
s_k=\bigl(t_k,\ \hat\lambda_k,\ \{o_j\}_{j\in B_k},\ \{q_v\}_{v=1}^{K},\ \{\pi_p\}_{p=1}^{P}\bigr),
\end{equation}
where $B_k$ is the set of released but undispatched orders, \rev{$K$ is the fleet size (\Drones{}} \rev{in the core tests)}, and $P=\Pads{}$ \rev{is the number of depot pads. To estimate the arrival rate, we express $t_k$ in minutes and use a window of $W=\RateWindowMin$\,min. Let $N_k(I)$ count the orders released during interval $I$ and observed by epoch $k$.} The estimated \rev{arrival rate in} orders per minute \rev{is}
\begin{equation}
\hat\lambda_k =
\begin{cases}
\bigl[N_k([0,t_k])+\lambda_0(W-t_k)\bigr]/W, & t_k<W,\\
N_k((t_k-W,t_k])/W, & t_k\ge W,
\end{cases}
\end{equation}
where $\lambda_0=\RatePrior{}$ orders/min. During startup, the prior fills only the unobserved portion of the window. For \rev{each} order $j$ \rev{in the backlog, the vector}
\[
o_j=(x_j,m_j,t_k-t^{\mathrm{rel}}_j,\sigma_j,u_j,E_j^{\mathrm{alone}})
\]
\rev{records the order's} location relative to the depot, mass, age, \rev{deadline} slack, urgency indicator, and \rev{energy requirement for a separate trip, in that order}. Slack is $\sigma_j=d_j-t_k-\tau_j$, where $d_j$ is the due time and $\tau_j$ is the \rev{takeoff-to-delivery} time for serving the order alone. Drone state $q_v=(\rho_v,\alpha_v,\omega_v,n_v,\mathbf{1}[v=i_k])$ records time until ready, airborne status, remaining committed wait, \rev{the number of} trips flown, and whether \rev{the current decision concerns drone} $v$. Pad state $\pi_p$ is the time until pad $p$ is \rev{available for takeoff}. The simulator also \rev{tracks} landing reservations \rev{and scheduled delivery} times. \rev{During validation and testing, it tracks airborne trajectories as well. These variables are absent from $s_k$. Identical observations can therefore lead to different ground holds.}

\rev{The simulator stores the future order table for replay, but the policy sees orders only after release. Conditional on a fixed Poisson rate, future arrivals are independent of past arrivals.} Under bursty demand, the clock \rev{identifies} the position within a \rev{\BurstMin{}-minute} period. \rev{The initial regime is randomly selected and hidden, so the recent rate estimate $\hat\lambda_k$ gives only a partial indication of the current regime.}

\rev{\emph{Actions.} At epoch $k$, let $\mathcal C_k$ contain the feasible trips returned by the generator in Section}~\ref{sec:candidates}. Before \rev{masking}, the action set is \rev{$\mathcal A_k^{\mathrm{pre}}=\mathcal W\cup\mathcal C_k$}, \rev{with} $\mathcal W=\{\WaitA,\WaitB,\WaitC\}$ \rev{in seconds} and \rev{$|\mathcal C_k|\leq\NCand$}. A wait reserves drone $i_k$ until \rev{the commitment expires. Other drones may serve orders in the meantime. Selecting a trip} assigns its orders to $i_k$ \rev{immediately. The learned policy's allowed set $\mathcal A_k$ equals $\mathcal C_k$ when at least one trip is feasible and either $|B_k|\geq\GuardBacklog$ or $\min_{j\in B_k}\sigma_j\leq\GuardSlackS\,\mathrm{s}$. Otherwise, $\mathcal A_k=\mathcal A_k^{\mathrm{pre}}$.}

\rev{A candidate trip must meet the payload and energy limits, have available takeoff and landing slots, and be scheduled to take off by the cutoff. In validation and testing, the simulator checks separation after the trip is selected. The candidate's predicted departure time and lateness exclude any resulting hold. If the hold would delay takeoff beyond the cutoff, the dispatch is refused, its orders remain in the backlog, and the drone makes no further decisions in that episode. No reported test reached this case. The simulated cost uses the actual departure and drop times.} If no \rev{trip} is feasible, the immediate, threshold, and grouping rules wait \WaitA\,s, \rev{while} the learned policy \rev{may choose any duration in $\mathcal W$. In the core tests, the learned policy had at least one feasible trip at every decision.}

After action $a_k$, the simulator advances to the next event. \rev{Actions} affect drone availability, pad reservations, and backlog composition. \rev{Future demand is exogenous.} The episode objective is
\begin{equation}\label{eq:cost}
J=\frac{E}{\sum_j E_j^{\mathrm{alone}}}+\frac{\bar w}{\WaitScaleMin\,\mathrm{min}}+\WLate\frac{L}{N}+\WUnf\frac{F}{N},
\end{equation}
where $E$ is \rev{total flight energy}, \rev{$\sum_j E_j^{\mathrm{alone}}$} \rev{is the energy required to deliver each requested order separately}, $N$ is the number of requested orders, \rev{$L$ is the number of late deliveries, and $F$ is the number of unfinished orders. We compute $\bar w$ across all requested orders, using the time from release to delivery for served orders and the time from release to the cutoff for unfinished orders. The weights specify the relative costs of these outcomes. With all other terms fixed, one additional late delivery contributes as much to $J$ as $\WLate\times\WaitScaleMin$ additional order-minutes of total delivery time. For an episode with $D$ decisions, the reward at decision $k$} is $r_k=-c_k$, \rev{where}
\begin{equation}\revon \label{eq:step}
c_k=\frac{E(a_k)}{\sum_j E_j^{\mathrm{alone}}}+\frac{\sum_j\bigl|[t_k,t_{k+1})\cap[t_j^{\mathrm{rel}},t_j^{\mathrm{del}})\bigr|}{N\cdot\WaitScaleMin\,\mathrm{min}}+\WLate\frac{L(a_k)}{N}+\mathbf{1}\{k=D\}\,\WUnf\frac{F}{N}.
\end{equation}
\rev{Here $E(a_k)$ is the energy used by the dispatched trip, and $L(a_k)$ is the number of late deliveries on that trip. Both are zero for a wait. The simulator evaluates the entire trip, including any ground hold, when it assigns the trip. For order $j$, $t_j^{\mathrm{rel}}$ is the release time and $t_j^{\mathrm{del}}$ is the delivery time or, for an unfinished order, the cutoff. For cost accounting, the} first interval starts at $-\infty$ and the last ends at $t_{D+1}=\infty$. \rev{The final decision thus accounts for all subsequent} waiting, including that of orders released later and \rev{orders on} trips that land after the cutoff. \rev{The indicator applies the unfinished-order penalty once, at the final decision.}

\begin{figure*}[t]
\centering
\includegraphics[width=\textwidth]{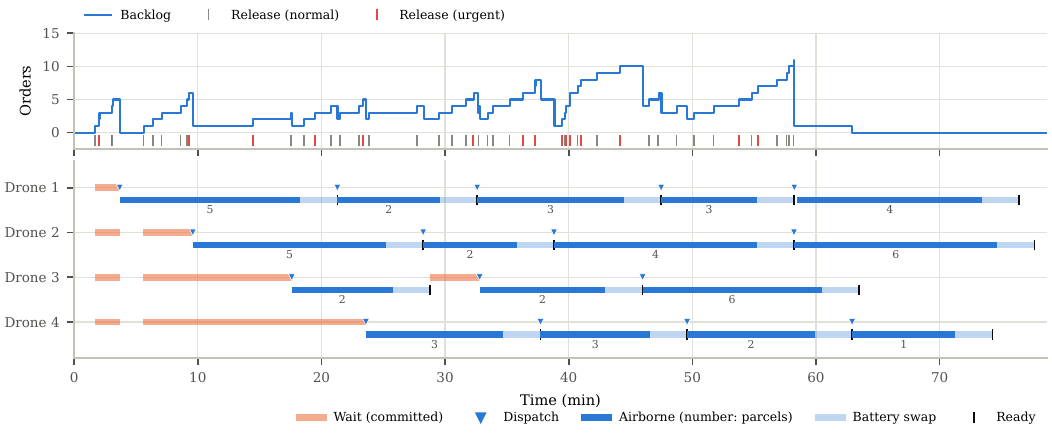}\\[2pt]
\includegraphics[width=\textwidth]{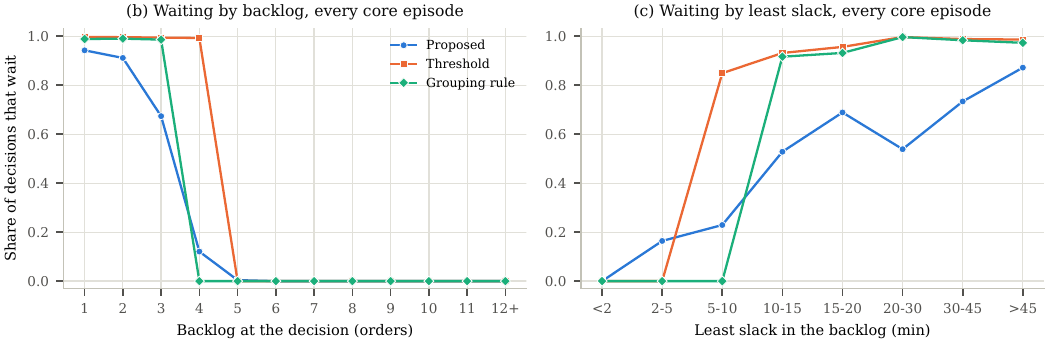}
\caption{(a) \rev{Backlog, order} releases, and each drone's waits, dispatches, flights, and battery swaps \rev{in one test episode in the mixed district (\RateMid{} orders/min, test seed \FigOneSeed). Panels (b) and (c) show the share} of decisions \rev{to} wait by backlog size and \rev{minimum deadline slack, respectively, across} all core test episodes.}
\label{fig:timeline}
\end{figure*}

\rev{Without discounting,} $\sum_k c_k=J$. \rev{This equality held to within} rounding error \rev{in} every core test episode of the learned policy. An episode without orders would have $J=0$ and no decisions. \rev{Every} test episode \rev{contained} orders. Maximizing expected return \rev{thus} minimizes expected episode cost. Because $N$ and the denominator \rev{of} the energy term are known only at \rev{the end of the episode, we use} replayed episode costs \rev{to label decisions during training}. Fig.~\ref{fig:timeline}(a) shows \rev{the} decisions in one test episode.

\section{Proposed Methodology}\label{sec:method}
\begin{figure*}
    \centering
    \begin{adjustbox}{max width=\linewidth}
    \includegraphics[width=0.90\linewidth]{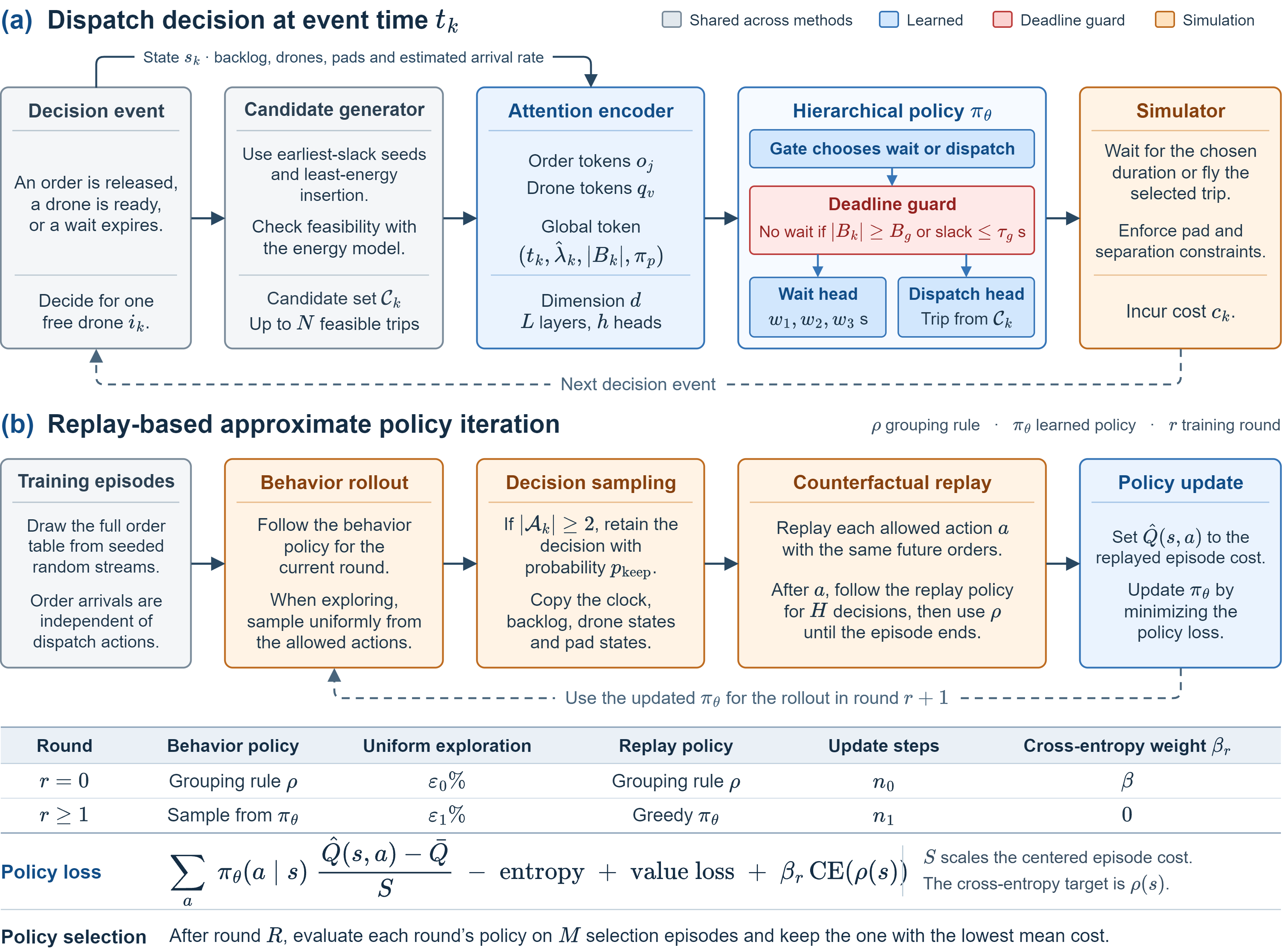}
    \end{adjustbox}
    \caption{\rev{Adaptive dispatch and policy training. (a) At $t_k$, the generator returns up to \NCand{} trips. In this panel alone, $N$ denotes the candidate limit. The guard applies only if a trip is feasible. Its thresholds are $B_g=\GuardBacklog$ orders and $\tau_g=\GuardSlackS$\,s. (b) Replay-based approximate policy iteration uses a sampling probability of $p_{\mathrm{keep}}=\PKeep$, a horizon of $H=\Horizon$ decisions in later rounds, and $M=\PickEpisodes$ selection episodes.}}
    \label{method_FC}
\end{figure*}

At each decision epoch, \rev{the} common generator proposes feasible delivery trips. An attention-based encoder represents the \rev{observed} backlog, fleet, and depot \rev{conditions}. A hierarchical policy with \rev{a} deadline safeguard decides whether to wait or dispatch and then selects a \rev{wait} duration or a candidate trip. \rev{During training, we replay each sampled decision under every allowed action using the same subsequent orders.} Fig.~\ref{method_FC} \rev{illustrates the method,} and Algorithm~\ref{alg:train} \rev{describes the training procedure}.

\begin{algorithm}[t]
\caption{Replay-\rev{based training} of the \rev{dispatch policy}}
\label{alg:train}
\small
\noindent\rule{\columnwidth}{0.5pt}\par\vspace{2pt}
\noindent\rev{\textbf{Inputs.}} Training episodes, grouping rule $\rho$, \rev{number of rounds after initialization} $R=\Rounds$, and anchor weight $\beta=\Anchor$.

\begin{algorithmic}[1]
\State Initialize $\pi_\theta$. Run $\rho$ \rev{on batches of training episodes} with $\EpsZero\,\%$ uniform exploration. \rev{For each decision with $|\mathcal A_k|\ge 2$, draw once to select it for labeling with probability $\PKeep$. Continue} until at least $\StatesZero{}$ decisions \rev{have been} labeled.
\State For each labeled decision \rev{$k$ and allowed} action \rev{$a\in\mathcal A_k$}, compute \rev{$\hat{Q}(s_k,a) = \text{\textsc{ReplayCost}}(X_k,a,\rho)$}.
\State Fit $\pi_\theta$ for $\StepsZero{}$ steps using the replay labels, entropy and value losses, and the anchor $\beta\,\mathrm{CE}(\rho(s))$.

\For{$r = 1, \dots, R$}
    \State \rev{Sample actions from} the current policy with $\EpsOne\,\%$ uniform exploration, labeling decisions as in \rev{round~0} until at least $\StatesOne{}$ decisions are labeled.
    \State Replay each \rev{allowed} action using the current \rev{greedy} policy for the next $\Horizon{}$ decisions and $\rho$ afterward.
    \State Fit $\pi_\theta$ for $\StepsOne{}$ steps \rev{without the anchor. Use the current labels and, if $r \ge 2$, those from the preceding round.}
\EndFor

\State \rev{Greedily evaluate the policy from each round for this seed on the same \PickEpisodes{} selection episodes.}
\State \Return the policy with the lowest mean cost.
\end{algorithmic}
\vspace{2pt}\noindent\rule{\columnwidth}{0.5pt}
\end{algorithm}

\subsection{Candidate delivery trip generation}\label{sec:candidates}
\rev{The generator considers seed} orders in ascending \rev{order of slack $\sigma_j$. This ranking accounts for the time needed to reach each customer, so it can differ from an ordering by due time alone. Starting with a seed order, the generator repeatedly chooses the feasible order and insertion position that add the least energy. It stops at \MaxStops{} parcels or when no further insertion is feasible. It retains both the resulting} trip and its first half. \rev{The generator processes seeds until it obtains \NCand{} distinct parcel sets or exhausts the available seeds. For each retained set, the generator chooses the stop sequence that minimizes the predicted number of late deliveries, breaking ties by minimizing modeled energy. Candidate~1 denotes the first trip returned by the generator. Immediate dispatch, batching, and the threshold rule dispatch candidate~1 from the orders eligible under each rule. The grouping rule and the learned policy can select other candidates.}

\subsection{Attention-based state representation}\label{sec:encoder}
The encoder represents \rev{the observation in Eq.}~\eqref{eq:state} as a set of order tokens, drone tokens, and one global token. Order and drone tokens encode $o_j$ and $q_v$, respectively. The global token contains $t_k$, $\hat\lambda_k$, backlog size $|B_k|$, and pad states $\pi_p$. \rev{In the notation of Fig.}~\ref{method_FC}\rev{(a), the encoder has dimension $d=\EncDim$, $L=\EncLayers$ attention layers, and $h=\EncHeads$ attention heads. For each candidate, the encoder pools the corresponding order tokens using attention. It combines the result with the trip energy relative to both separate deliveries and the battery budget, the payload, the number of stops, the departure delay, the minimum slack after departure, the predicted number of late parcels, and the fraction of urgent orders.} A wait action is represented by its duration.

\subsection{Hierarchical dispatch and deadline safeguard}\label{sec:guard}
A gate uses the global context and the mean and maximum candidate embeddings to choose between waiting and dispatching. \rev{The corresponding conditional head then selects a wait duration or a candidate trip. Both levels use greedy inference at deployment. This structure prevents the policy from choosing a wait solely because the probability of dispatch is spread across several trips.}

\rev{If at least one trip is feasible}, the guard masks all waits when the backlog \rev{reaches \GuardBacklog{}} \rev{orders or the minimum deadline slack falls to \GuardSlackS\,s or less} (Section~\ref{sec:mdp}). \rev{The backlog threshold is twice the maximum number of parcels per trip. Table}~\ref{tab:masks} \rev{lists the actions available to each principal method and the share of dispatches for which waiting was unavailable.}

\subsection{Replay-based policy learning}\label{sec:training}
\emph{Replayed decisions.} Order arrivals are independent of dispatch actions, permitting counterfactual replay. Before \rev{each} training episode, \rev{we use seeded random streams to generate the entire} order table, \rev{including} release times, locations, masses, urgency indicators, and deadlines. \rev{The training simulator uses tabulated flight times, omits separation holds, and makes no further random draws.} A separate stream controls training randomness, including \rev{decisions about which observations to label, uniform exploration, and sampling from the} behavior policy.

\rev{When $|\mathcal A_k|\geq 2$, the decision is labeled with probability \PKeep{}.} The simulator copies the clock, release index, backlog, \rev{times at which drones become ready or waits} end, trip counts, \rev{and} pad reservations. \rev{It also copies the trips already flown and the dispatch, takeoff, and delivery times of assigned orders. These data constitute the full training state because training omits separation holds and thus does not require airborne trajectories.} The copies share read-only order and flight-leg tables. For \rev{each} allowed action \rev{$a\in\mathcal A_k$}, \rev{the simulator} applies $a$ \rev{to a separate copy} and runs \rev{the episode} to completion \rev{using} the same future orders. In round~0, the grouping rule $\rho$ \rev{determines all subsequent actions. In later rounds, the simulator follows the current greedy policy for \Horizon{} decisions and then switches to $\rho$.} The resulting episode cost is $\hat Q(s,a)$. \rev{Each label estimates the consequences of choosing $a$ for one realization of future demand under the stated continuation policy. It does not average over all possible future orders. Only released orders enter the policy input.}

\emph{Replay verification.} \rev{For training seed~0, we relabeled} the first training episode \rev{in each of rounds}~0 and~1 \rev{using the original} code and \rev{random} streams. \rev{The two episodes contained} \AuditLabelsZero{} and \AuditLabelsOne{} labeled decisions, \rev{respectively,} with \AuditBranchesZero{} and \AuditBranchesOne{} \rev{replay} branches. \rev{Each} branch started from its parent's state and read the \rev{same} order table \rev{without modifying it}. A second replay \rev{produced} identical costs. \rev{The behavior policy selected} the same actions with and without \rev{replay. Using the same PyTorch version as in training (\TorchVer), we reproduced every logged label in round~0 and all \AuditLabelsOne{} labels in round~1 bit for bit.}

At \AuditCf{} labeled decisions, we replaced \rev{all unreleased orders with different orders scheduled for later release. The replay labels changed, but the policy inputs, masks, outputs, and actions remained identical across all \AuditCfDecisions{} decisions up to and including the points of replacement.}

\rev{\emph{Decision counts.} Each call to the policy for one available drone counts as one decision. In round}~0 of training seed~0, \rev{we recorded} \CntDecZero{} decisions in \CntEpZero{} episodes. Of these \rev{decisions}, \CntMultiZero{} allowed two or more actions, and \CntLabZero{} of those (\CntShareZero\,\%) were labeled, with \CntBranchZero{} replays (\CntBranchPer{} per labeled decision). \rev{We collect} episodes in batches until \rev{we have} at least \StatesZero{} labeled decisions in round~0 or \StatesOne{} in \rev{each later round. The final batch can raise the count slightly above the minimum. Across all \RoundNets{} rounds for} seed~0, \rev{we} labeled \TrainStates{} decisions from \CntEpAll{} episodes. \rev{Across the \MainSeeds{} seeds, the total number of labeled decisions per seed ranged from \TrainStatesLo{} to \TrainStatesHi.}

\emph{Loss.} The \rev{policy's expected-cost term} is linear in the \rev{replay} labels. It \rev{equals} $\sum_a\pi_\theta(a\mid s)\,(\hat Q(s,a)-\bar Q(s))/\Scale$, where $\bar Q(s)$ is the mean \rev{cost} over the allowed actions \rev{and the denominator is the cost scale $S$ in Fig.}~\ref{method_FC}\rev{(b). The training loss subtracts an entropy bonus with coefficient \Entropy{} and adds a squared-error value loss with coefficient \ValueCoef{}.} The value head shares the encoder but takes no part in choosing actions. Its target is $C_{\mathrm{acc}}(s)-\bar Q(s)$, the negative of the \rev{mean remaining} cost over allowed actions, where $C_{\mathrm{acc}}(s)$ is the cost accrued before the decision. \rev{At each optimization step, we draw} \FitBatch{} labeled decisions uniformly with replacement and \rev{apply} an Adam \rev{update with the gradient norm clipped to} \GradClip. \rev{The update does not take a maximum over noisy labels.}

\emph{Regularized first round.} \rev{In round~0, we initialize} the policy with random weights and \rev{perform} $\StepsZero{}$ optimization steps at learning rate $\LrZero{}$. When the grouping-rule action is feasible, the loss includes a cross-entropy term, weighted by \Anchor{}, between the policy distribution and the one-hot grouping-rule action. This term \rev{encourages the initial policy to follow} the tuned grouping rule. Although motivated by conservative policy iteration~\citep{kakade2002}, the procedure does not implement conservative policy iteration and provides no guarantee of monotonic improvement. \rev{Without the anchor, the initial policies had higher selection costs, and one cost more than both tuned rules. In later rounds, each unanchored policy achieved a lower mean cost on the selection set than both rules (Section}~\ref{sec:results}).

\rev{\emph{Policy updates.} In rounds~1--\Rounds{}, the behavior policy samples an action from the current policy, with a uniform exploration probability of \EpsOne\,\%. For each decision with at least two allowed actions, a single draw selects the decision for labeling with probability \PKeep. We replay all allowed actions against the same subsequent orders and continue sampling until the round contains at least \StatesOne{} labeled decisions.} Each round then performs $\StepsOne{}$ optimization steps at learning rate $\LrOne{}$. From \rev{round}~2 onward, the training set also includes labels generated in the preceding round. Each of the \MainSeeds{} seeds produces \RoundNets{} \rev{policies, one per} round. \rev{For each training seed, we select the round with the lowest mean cost on \PickEpisodes{} independently generated selection episodes (seeds \PickLo--\PickHi). We then evaluate that policy greedily on the held-out test episodes.} The replay-based rounds use no policy-gradient updates.

\subsection{Algorithmic procedure}\label{sec:algo}
\textit{Decision.} At each event epoch, the policy selects an action for one free drone, as illustrated in Fig.~\ref{method_FC}(a) and \rev{described in Section}~\ref{sec:guard}. It first constructs up to \NCand{} candidate delivery trips using the common generator and encodes the current \rev{observation} and candidate actions. \rev{The deadline guard masks all waits when its conditions hold.} The gate then greedily selects either \textsc{wait} or \textsc{dispatch}. \rev{The} corresponding conditional head greedily selects a waiting duration or candidate delivery trip. The simulator subsequently advances to the next event epoch.

\textit{Training.} Training proceeds in rounds, as shown in Fig.~\ref{method_FC}(b) and Algorithm~\ref{alg:train}. In \rev{round}~0, the grouping rule $\rho$ generates behavior with \EpsZero\,\% uniform exploration until at least \StatesZero{} \rev{decisions} have been labeled. For each \rev{labeled decision, every allowed} action is replayed using the same \rev{sequence of future orders}, with $\rho$ as the continuation policy. The resulting labels train the policy using the anchored loss with weight $\beta=\Anchor$. In each of the subsequent $R=\Rounds$ rounds, the current policy generates behavior with \EpsOne\,\% uniform exploration until at least \StatesOne{} \rev{decisions} have been labeled. For these rounds, the replay continuation follows the current greedy policy for \Horizon{} decisions and then follows $\rho$. The policy is trained with the unanchored loss using labels from the current round and, from \rev{round}~2 onward, labels from the preceding round. \rev{For each seed, we choose the policy with the lowest mean selection-set cost across all rounds, including round~0.}

\section{Experimental Design}\label{sec:design}
This section describes the simulation scenarios, operating conditions, comparison methods, and evaluation protocol. The design uses held-out test instances and paired episode realizations to compare policies under identical demand, fleet, and operational conditions.

\subsection{Scenarios and operational settings}
\rev{We simulate} three districts \rev{in northern} Dammam, Saudi Arabia, each \rev{measuring} \Districts{}. \rev{Buildings cover \RwBuiltSparse\,\%, \RwBuiltMixed\,\%, and \RwBuiltDense\,\% of the land in the sparse, mixed, and dense districts, respectively. Each district contains \PointsSparse{} delivery points. We use \PointsTrainSparse{} points per district for training, validation, and policy selection and reserve the remaining \PointsTestSparse{} for testing.}

\rev{We screened candidate districts for a minimum distance of 5\,km from mapped aerodromes, heliports, helipads, and runways. We also excluded military areas. The nearest mapped aviation feature was a helipad \RwClearKm\,km away. We chose the 5\,km screening distance for this study. Section~107.10(a)(3)(iv) of the Saudi General Authority of Civil Aviation Regulations (GACAR Part~107, Version~5.0) specifies an 8\,km restriction around the movement area of a controlled aerodrome for Open-category flights~\citep{gacar107}. All mapped aerodromes were farther than 8\,km from the study districts.}

\rev{For each episode, we select one eligible hourly meteorological report (METAR) from the Iowa Environmental Mesonet archive for King Fahd International Airport in Dammam (\RwStation)~\citep{iem_asos}. The data split and episode seed determine which report we select. We group the eligible hours into \RwClasses{} weather classes defined by four wind directions and two wind strengths (light and fresh). Wind speeds at 10\,m range from \RwWindLo{} to \RwWindHi\,m/s, and temperatures range from \RwTempLo{} to \RwTempHi\,$^\circ$C. The weather class remains fixed throughout the episode, including any flight time beyond the selected hour.}

Three \rev{screening criteria follow} the Open-category rules \rev{in} GACAR Part~107~\citep{gacar107}. \rev{We exclude night flights} (Section~107.35), \rev{require} visibility of at least 5\,km (Section~107.59(c)), and \rev{require} at least 500\,ft \rev{of vertical clearance below clouds at the regulatory ceiling of} 400\,ft (Sections~107.59(b) and~107.59(d)(1)). \rev{The last condition excludes clouds below 900\,ft. Our daylight criterion is stricter than the regulation because we require the sun to remain above the horizon for the entire hour. We initially applied a visibility threshold of 3~statute miles (4.8\,km). No station report in the data fell between that threshold and 5\,km, so both thresholds selected the same hours.}

\rev{We also excluded hours with reported precipitation, storms, or dust. These exclusions} are study assumptions. \rev{Section~107.57(a) requires an assessment of local weather but specifies no limits for these conditions. We applied} the aircraft's rated \rev{temperature and wind} limits of 40\,$^\circ$C and 8\,m/s, \rev{respectively, evaluating wind speed} at the \rev{highest cruise} layer. \rev{We also required} any reported \rev{gusts to be} at most 8\,m/s. \rev{In the training years, \RwFlyablePct\,\% of the delivery hours met all criteria. Urban operations} beyond visual line of sight \rev{fall} outside the Open category. \rev{We assume that the operator holds the required} Specific-category authorization, whose conditions the authority sets (Sections~107.10(b) and~107.133).

Training, validation, tuning, and \rev{policy selection use observations} from \RwTrainFrom{}--\RwTrainTo. \rev{Test episodes use observations} from \RwTestFrom{}--\RwTestTo. \rev{Orders are independent of wind, and all methods face the same orders and wind conditions within each episode.}

The core experiment \rev{combines} the three districts with arrival rates \rev{of} \RateLo, \RateMid{}, and \RateHi{} orders/min. \rev{Each district--rate combination has \CoreEpisodes{} episodes with \Drones{} drones and an urgent-order probability of \UrgentShare\,\%. In the mixed district at \RateMid{} orders/min, the interaction tests vary the demand pattern (steady or bursty), fleet size (\Drones{} or \InterFleet{} drones), and share of urgent orders (\UrgentMinPct\,\% to \UrgentMaxPct\,\%). Additional experiments vary arrival rates from \SweepRateLo{} to \SweepRateHi{} orders/min, the mix of urgent and regular orders, and fleet size from \FleetMin{} to \FleetMax{} drones. Each setting has \InterEpisodes{} episodes.}

\begin{figure*}[t]
\centering
\includegraphics[width=\textwidth]{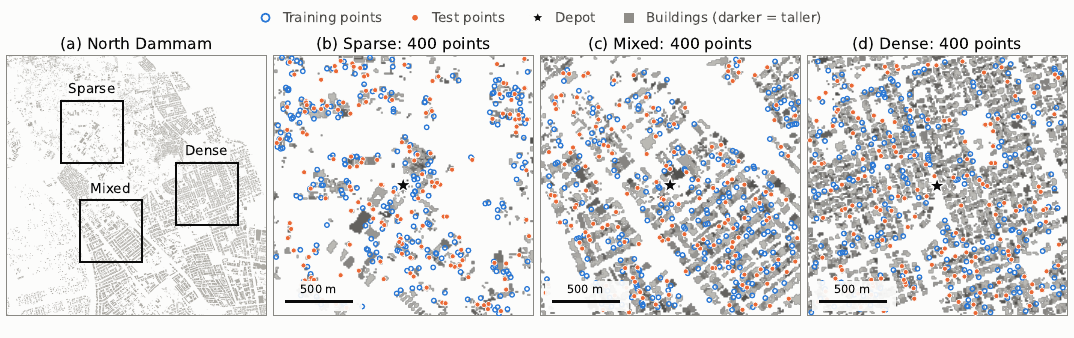}
\caption{\rev{(a) Locations of the} three study districts \rev{in northern Dammam. Panels (b)--(d) show the buildings, depot, and delivery points in each district. Building footprints are from} Overture Maps.}
\label{fig:map}
\end{figure*}

\rev{For each training episode, we draw a district and a demand regime uniformly at random.} The \rev{four regimes} are steady demand at \RateLo, \RateMid{}, \rev{or} \RateHi{} orders/min and bursty demand \rev{averaging \RateMid{}} \rev{orders/min. All use an urgent-order probability of \UrgentShare\,\% and a fleet of \Drones{} drones. We tune the} threshold and grouping rules on validation episodes from the same four regimes. \rev{We tune} the regime-\rev{specific threshold} rule and the batching intervals \rev{under} steady demand. Table~\ref{tab:settings} \rev{summarizes the} settings. Training uses precomputed trip tables for each \rev{weather} class. \rev{Validation} and testing \rev{include} separation holds. Fig.~\ref{fig:map} shows the three districts, their buildings \rev{and} depots, and \rev{the} training and test delivery points.

\begin{table}[t]
\centering
\caption{Scenario and learning parameters.}
\label{tab:settings}
\footnotesize
\begin{tabular}{@{}p{0.14\columnwidth}p{0.82\columnwidth}@{}}
\toprule
Item & Setting \\
\midrule
Districts & sparse / mixed / dense, \Districts{} squares in north Dammam, $\ge$\RwClearKm\,km from any aerodrome; \PointsSparse{}, \PointsMixed{}, \PointsDense{} delivery points \\
Fleet & \Drones{} DJI Matrice~600~Pro (\FrameMass\,kg, \FramePayload\,kg payload, \FrameWh\,Wh); \Pads{} pads, \PadSlotS\,s each; \SwapS\,s swap; $\le$\MaxStops{} stops; \Reserve\,\% reserve \\
Wind & one measured class per day (\RwClasses{} classes, \RwWindLo--\RwWindHi\,m/s at 10\,m, station \RwStation); training and validation days \RwTrainFrom--\RwTrainTo, test days \RwTestFrom--\RwTestTo \\
Orders & Poisson, released over \ArrivalMin\,min, served until \CutoffMin\,min; $\mathcal U(\MassLo,\MassHi)$\,kg; \RateLo, \RateMid{}, or \RateHi{} per min \\
Bursts & mean \RateMid{} per min; \BurstMin-min periods at \BurstLo{} and \BurstHi{} times the mean, alternating \\
Deadlines & \UrgentShare\,\% urgent, due \UrgentDueMin\,min after release; others \NormalDueMin\,min (soft) \\
Decision events & an order released, a drone ready, a wait ended \\
Actions & wait \WaitA, \WaitB{}, or \WaitC\,s, or one of $\le$\NCand{} candidate sorties; waits masked at $\ge$\GuardBacklog{} queued orders or $\le$\GuardSlackS\,s slack \\
Cost & energy ratio $+$ mean wait$/$\WaitScaleMin\,min $+$ \WLate{}$\times$late $+$ \WUnf{}$\times$unfinished fraction \\
Encoder & \EncDim-d, \EncLayers{} attention layers, \EncHeads{} heads; two-level policy head \\
Round 0 & $\ge$\StatesZero{} labeled decisions under the grouping rule (\EpsZero\,\% uniform); \StepsZero{} steps at $\LrZero$; anchor (regularizer) weight \Anchor \\
Rounds 1--\Rounds & $\ge$\StatesOne{} labeled decisions each under the current policy, sampled (\EpsOne\,\% uniform); \StepsOne{} steps at $\LrOne$ \\
Replay & a decision with $\ge2$ allowed actions labeled with $p=\PKeep$; every allowed action replayed once to the end on a copy of the state and the same orders; continuation: the rule (round 0), else the policy greedy for \Horizon{} decisions, then the rule \\
Fit & batches of \FitBatch{} labeled decisions drawn with replacement; Adam; gradient norm $\le$\GradClip; cost scale \Scale \\
Seeds and pick & \MainSeeds{} training seeds (ablations \AblSeeds); per run the round with the lowest cost on \PickEpisodes{} independent selection episodes \\
% Seeds and pick & \MainSeeds{} training seeds (ablations \AblSeeds); per run the round with the lowest cost on \PickEpisodes{} training episodes \\
Baselines & threshold $n=\ThrN$, \ThrSlackMin\,min; grouping rule $n=\GrpN$, \GrpSlackMin\,min (both tuned on validation); OR-Tools every \RhEveryMin\,min, \RhSolverS\,s per call \\
Tests & \CoreEpisodes{} episodes per district and rate; \InterEpisodes{} per interaction and sweep setting; new orders on held-out points \\
Metrics & EC (episode cost $J$), EPO (energy per requested order), P95 (95th-percentile order-to-delivery time), DT (decision compute per episode); delivered and late shares \\
Software & Python \PyVer, NumPy \NumpyVer, SciPy \ScipyVer, PyTorch \TorchVer{} (CPU), OR-Tools \OrtoolsVer; one workstation (\CpuName) \\
Reproducibility & fixed seeds for orders, training and actions; map, pools and frame pinned by SHA-256; every number in the text generated from the result files \\
\bottomrule
\end{tabular}
\end{table}

\subsection{\rev{Baseline policies and hindsight reference}}\label{sec:baselines}
\rev{Under \emph{immediate dispatch}, a free drone takes the first feasible candidate. If none is available, it waits \WaitA\,s. With \emph{fixed-interval batching}, orders become eligible for dispatch at the next batch boundary. We test intervals of \IntervalA, \IntervalB{}, and \IntervalC\,min.}

\rev{The \emph{threshold} rule dispatches candidate~1 if a trip is feasible and either the backlog reaches $n$ orders or the least slack is at most $s$ minutes (Table}~\ref{tab:masks}). \rev{Otherwise, it} waits \WaitA\,s. \rev{We chose the} pair $(n,s)=(\ThrN,\ThrSlackMin\,\mathrm{min})$ on validation episodes \rev{using} a grid of \GridSize{} pairs ($n=\GridN$, $s=\GridS$\,min) that \rev{included the prespecified} values. \rev{The selected pair lies in the interior of the grid.} A \emph{regime-tuned} version \rev{uses the known arrival rate to select a parameter pair for each} district and rate.

The \emph{grouping rule} \rev{uses the same type of trigger with separately tuned parameters} ($n=\GrpN$, $s=\GrpSlackMin$\,min). \rev{When the trigger is active, the rule selects the trip with the lowest energy per parcel among those predicted to meet all deadlines. If every feasible trip is predicted to be late, it sends candidate~1, as the threshold rule does. The grouping rule thus determines both when to dispatch and which trip to send.}

\emph{Rolling-horizon OR-Tools}~\citep{ortools} replans every \RhEveryMin\,min for \rev{all released orders still awaiting flight. Each drone is available to the planner from its ready time. The planner constructs its own routes, allows \RhSolverS\,s of search per call, and applies a repair step using exact energy calculations.} It \rev{minimizes} energy with soft upper \rev{bounds on delivery times} and a small makespan term. \rev{It omits the explicit waiting-time cost in $J$. Each} drone flies its next planned trip when it \rev{becomes} ready. \rev{The threshold and grouping rules respond to the same types of events as the learned policy. Their actual decision times can differ because earlier actions affect drone availability.} Section~\ref{sec:sens} \rev{examines the effects of varying the} OR-Tools time limit and replanning \rev{schedule}.

\rev{We also retest \emph{flat PPO}, the first design described in Section}~\ref{sec:attempts} \rev{(attempt~1 in the tables and figures). On \HindEpisodes{} episodes per arrival rate in the mixed district, we evaluate a \emph{hindsight} reference that knows all future orders and selects the action with the lowest replayed cost at each decision. This reference illustrates performance with access to future demand. It provides no bound on the optimal cost.}

\subsection{Performance metrics}\label{sec:metrics}
\rev{We evaluate the following four} metrics.
\begin{itemize}
\item \emph{Episode cost} (EC) \rev{is the weighted cost} $J$ in Eq.~\eqref{eq:cost}.

\item \rev{\emph{Energy per order} (EPO) is flight energy in Wh divided by the number of requested orders.}

\item \rev{\emph{95th-percentile delivery time} (P95) is the within-episode 95th percentile of elapsed time from release to delivery, in minutes. We average these percentiles across episodes.}

\item \emph{\rev{Decision time per episode}} (\rev{DT) is the total} wall-clock time \rev{in seconds spent on decisions within} one episode, including candidate generation, policy inference, and solver \rev{calls, as} applicable.

\end{itemize}
\rev{Table}~\ref{tab:main} \rev{also reports requested and delivered order counts, mean and maximum delivery times, the fraction of orders delivered late, parcels per trip, pad waiting time, and decision times.}

\subsection{Paired evaluation and statistical treatment}\label{sec:paired}
\rev{All methods receive the same orders within a} test episode. \rev{We checked} \RowsChecked{} rows \rev{of results} against the recorded order hashes. The test episode is the unit of replication, and comparisons are paired by episode. \rev{For each learned policy, we average the results across training seeds within each episode. For the key claims, we report a bootstrap interval over training seeds and test episodes and a $t$ interval over the mean paired differences for the training seeds.} At each rate, \rev{we pool episodes from} the three districts. \rev{Episodes from different districts are independent because the key for every random stream includes the district.} Each bootstrap draw resamples the pooled episodes with replacement, keeping \rev{results from} all methods \rev{for a given} episode together, and resamples each learner's training seeds independently. \rev{Each bootstrap interval uses \BootDraws{} draws and the percentile method.} Within a district, a test seed gives the same unit-rate arrival stream at every rate, so claims at different rates are dependent. \rev{The} Bonferroni bound holds under any dependence \rev{structure. For comparisons with both intervals, we classify a difference as resolved only if both exclude zero in the same direction.}

\rev{The six primary comparisons were specified before experimentation. K1--K3 compare the learned policy with the threshold rule, and K4--K6 compare it with the best fixed batching interval at each rate. The requirement that both intervals exclude zero in the same direction was added before the first test. The six primary comparisons use a Bonferroni-adjusted confidence level of $1-0.05/6$, approximately \AlphaKey\,\% per comparison. We specified the three secondary comparisons} with the grouping rule (K7--K9) after the first \rev{prototype test} and before \rev{subsequent tests. They use} the same \rev{nominal} level and \rev{do} not enter the success criterion.

\rev{For the nine comparisons considered together, Table}~\ref{tab:claims} \rev{reports both intervals for each comparison at a nominal confidence level of $1-0.05/9$ (approximately \AlphaJoint\,\%). The Bonferroni adjustment covers these nine comparisons. Other comparisons, including those with rolling OR-Tools, are descriptive and use \AlphaDesc\,\% intervals without correction for multiple comparisons.}

\subsection{\rev{Prespecified protocol}}\label{sec:prereg}
\rev{We wrote and dated the protocol before running any experiments. It specified the} settings, data splits, key \rev{comparisons, and decision} rule. \rev{We recorded subsequent changes in dated amendments. Because the protocol was never} deposited in a public registry, its dates cannot be \rev{independently} verified. \rev{We describe} the claims and success criterion \rev{as prespecified}. Before the first design \rev{was tested}, amendments added the $t$ interval to the \rev{decision} rule and, after \rev{we reviewed the} validation results, changed \rev{the} primary evaluation \rev{of that design} from greedy to sampled actions. \rev{To meet the success criterion, both primary comparisons at the same arrival rate had to favor the learner under the two-interval rule, with no reduction in the delivery rate. Meeting these conditions at one or more rates was sufficient.}

The method reported here \rev{was} the third design evaluated under this criterion. \rev{We fixed each design before testing it and used a new set of test seeds for each design.} Section~\ref{sec:attempts} reports all three. The prototype \rev{experiments used} a numerical H\rev{-}frame \rev{model} with an uncalibrated power model, \rev{a single} fixed wind, and districts in Al Khobar.

\rev{We then repeated the entire evaluation} of the third design in the setting \rev{described in} Sections~\ref{sec:energy_model} and~\ref{sec:design}. \rev{We specified this rerun} before it began \rev{and repeated} every step \rev{from rule tuning through testing, retaining} the same design, seeds, \rev{comparisons}, and success criterion. \rev{We also reran flat PPO from the first design and the unanchored replay rounds from the second design as comparators.}

\rev{We specified the supplementary analyses for the rerun before conducting them. These analyses comprised replay verification, counts of forced dispatches, and tests of comparator sensitivity. In} the prototype \rev{study, an initial} replay verification preceded its \rev{formal} specification. \rev{These descriptive analyses did not change any method under test. We added some} other descriptive analyses after \rev{inspecting the} test results. \rev{None contributed to the success criterion.}

\section{\rev{Results and Discussion}}
\label{sec:results}
\rev{We first compare energy use and delivery times, then examine waiting behavior, demand bursts, and the ablation results. We report the primary and secondary comparisons separately from the descriptive analyses of computation time and planner settings.}

\subsection{Energy and service}
Table~\ref{tab:main} \rev{summarizes the \RateEpisodes{} paired test episodes} at each arrival rate \rev{across} the three districts. \rev{For each learned policy, we average results over training seeds within each episode. The reported mean, 95th percentile (P95), and maximum delivery times are averages of the corresponding within-episode statistics. The last column} reports the median and 95th percentile \rev{of decision times} on one thread. \rev{Section}~\ref{sec:hindsight} \rev{reports OR-Tools planning calls separately.}

The learned policy \rev{had} the lowest mean cost at \rev{all three rates. In order of increasing arrival rate, its mean costs were \CostFullA, \CostFullB{}, and \CostFullC. The corresponding costs were} \CostThrA, \CostThrB{}, and \CostThrC{} for the threshold rule and \CostGrpA, \CostGrpB{}, and \CostGrpC{} for the grouping rule. \rev{Every method delivered all requested orders in the core tests. Relative to} the threshold rule, the learned policy \rev{reduced} mean delivery time by \WaitCutA, \WaitCutB{}, and \WaitCutC\,min, \rev{respectively}.

\rev{The learned policy used \WhDiffA\,Wh more per order than the threshold rule at \RateLo{} orders/min and \WhLevelMid\,Wh more at \RateMid{} orders/min. At \RateHi{} orders/min, the respective means were \WhreqFullC{} and \WhreqThrC\,Wh per order. The learned policy also used less energy per order than the grouping rule at this rate. At the highest core rate, \LateFullC\,\% of orders were delivered late under the learned policy, compared with \LateThrC\,\% under the threshold rule. Following \citet{wang2025}, who report mean delay, maximum delay, and the fraction of delayed orders, we distinguish elapsed delivery time from the proportion of orders that missed their deadlines. The mean} ground hold before \rev{takeoff (pad wait) was at most} a few seconds for every method.

\rev{We also evaluated the policy by sampling actions. Mean cost differences between the sampled and greedy policies were \SampAD, \SampBD{}, and \SampCD{} in order of increasing arrival rate. None met the two-interval criterion.}

\rev{\emph{Dependence on the delivery-time weight.} At \RateLo{} orders/min, the learned policy trades higher energy use for shorter delivery times. To illustrate this trade-off, suppose that the delivery-time term in Eq.}~\eqref{eq:cost} \rev{is multiplied by $b$, with the other weights and all simulated outcomes fixed. Using the rounded summary values in Tables}~\ref{tab:main} \rev{and}~\ref{tab:claims}, \rev{the cost difference relative to the threshold rule at $b=1/2$ is approximately $\KOneD+\WaitCutA/(2\times\WaitScaleMin)\simeq\HalfTimeGap$. The two mean costs are then close. This calculation illustrates the sensitivity of the ranking to the chosen weights. It does not estimate uncertainty or the performance of a policy retrained under a different objective.}

\begin{table*}[t]
\centering
\caption{Main comparison at each arrival rate}
\label{tab:main}
\scriptsize
\setlength{\tabcolsep}{3pt}
\renewcommand{\arraystretch}{0.95}
\resizebox{\textwidth}{!}{%
\begin{tabular}{@{}lrrrrrrrrrr@{}}
\toprule
Method & Req./deliv. & Wh/order & Wait (min) & p95 (min) & Max (min) & Late (\%) & Parcels/sortie & Pad wait (s) & Cost & Decision (ms) \\
\midrule
\multicolumn{11}{@{}l}{\emph{0.5 orders per min}} \\
Immediate & 30.0/30.0 & 101.6 & 5.8 & 12.7 & 15.4 & 0.0 & 1.42 & 0.7 & 0.986 & 0.15 / 2.69 \\
Batch 5 min & 30.0/30.0 & 87.1 & 8.9 & 15.3 & 17.4 & 0.1 & 2.52 & 0.6 & 0.909 & 0.01 / 4.38 \\
Batch 15 min & 30.0/30.0 & 76.2 & 15.1 & 23.9 & 26.8 & 2.3 & 3.90 & 2.3 & 0.964 & 0.01 / 13.2 \\
Batch 30 min & 30.0/30.0 & 68.6 & 22.7 & 37.0 & 40.3 & 15.0 & 4.59 & 8.3 & 1.277 & 0.01 / 16.9 \\
Threshold & 30.0/30.0 & 77.2 & 13.6 & 28.1 & 39.2 & 0.4 & 4.19 & 0.5 & 0.909 & 0.01 / 0.01 \\
Threshold, regime-tuned & 30.0/30.0 & 80.6 & 11.5 & 24.0 & 34.7 & 0.1 & 3.51 & 0.5 & 0.897 & 0.01 / 0.02 \\
Grouping rule & 30.0/30.0 & 81.4 & 11.2 & 28.4 & 41.6 & 0.1 & 2.46 & 0.3 & 0.900 & 0.01 / 0.01 \\
Rolling OR-Tools & 30.0/30.0 & 82.0 & 11.2 & 19.2 & 22.4 & 0.2 & 2.87 & 0.6 & 0.908 & 0.00 / 5003 \\
Flat PPO (attempt 1) & 30.0/30.0 & 96.2 & 6.8 & 14.1 & 18.9 & 0.0 & 1.52 & 0.4 & 0.955 & 3.17 / 6.65 \\
Proposed & 30.0/30.0 & 82.4 & 9.2 & 18.1 & 24.3 & 0.0 & 2.42 & 0.4 & \textbf{0.874} & 3.72 / 7.89 \\
\addlinespace
\multicolumn{11}{@{}l}{\emph{1.0 orders per min}} \\
Immediate & 60.5/60.5 & 78.8 & 10.9 & 20.6 & 26.5 & 0.5 & 3.03 & 1.0 & 0.882 & 2.56 / 15.9 \\
Batch 5 min & 60.5/60.5 & 75.2 & 12.7 & 21.8 & 27.3 & 0.8 & 3.96 & 1.4 & 0.885 & 1.18 / 15.0 \\
Batch 15 min & 60.5/60.5 & 68.5 & 17.2 & 27.1 & 31.4 & 4.3 & 4.64 & 3.2 & 0.970 & 4.02 / 18.9 \\
Batch 30 min & 60.5/60.5 & 61.6 & 26.8 & 44.9 & 52.4 & 18.6 & 5.15 & 6.3 & 1.357 & 8.04 / 20.9 \\
Threshold & 60.5/60.5 & 72.4 & 12.8 & 26.0 & 43.3 & 0.5 & 4.70 & 0.9 & 0.857 & 0.01 / 3.40 \\
Threshold, regime-tuned & 60.5/60.5 & 73.2 & 12.4 & 24.6 & 41.5 & 0.4 & 4.43 & 1.0 & 0.857 & 0.01 / 4.79 \\
Grouping rule & 60.5/60.5 & 72.5 & 11.7 & 25.0 & 46.8 & 1.6 & 3.15 & 0.6 & 0.861 & 0.01 / 9.49 \\
Rolling OR-Tools & 60.5/60.5 & 70.5 & 14.0 & 25.0 & 31.5 & 0.8 & 3.90 & 1.0 & 0.865 & 0.36 / 5007 \\
Flat PPO (attempt 1) & 60.5/60.5 & 75.6 & 11.2 & 23.6 & 35.7 & 0.3 & 2.73 & 0.7 & 0.854 & 5.81 / 19.4 \\
Proposed & 60.5/60.5 & 72.6 & 11.0 & 21.5 & 31.2 & 0.2 & 3.30 & 0.8 & \textbf{0.822} & 5.12 / 17.6 \\
\addlinespace
\multicolumn{11}{@{}l}{\emph{1.5 orders per min}} \\
Immediate & 90.1/90.1 & 66.3 & 16.2 & 36.0 & 51.6 & 3.4 & 4.22 & 1.2 & 0.919 & 10.8 / 22.0 \\
Batch 5 min & 90.1/90.1 & 65.1 & 18.0 & 37.0 & 52.2 & 5.0 & 5.00 & 1.5 & 0.971 & 9.45 / 21.0 \\
Batch 15 min & 90.1/90.1 & 62.2 & 21.8 & 39.5 & 52.5 & 10.1 & 5.26 & 3.7 & 1.111 & 11.9 / 21.9 \\
Batch 30 min & 90.1/90.1 & 56.8 & 32.6 & 55.0 & 67.3 & 25.4 & 5.46 & 3.8 & 1.548 & 14.3 / 23.5 \\
Threshold & 90.1/90.1 & 64.1 & 16.9 & 38.7 & 56.8 & 3.5 & 5.27 & 1.1 & 0.914 & 0.01 / 15.0 \\
Threshold, regime-tuned & 90.1/90.1 & 64.7 & 16.6 & 37.2 & 54.3 & 3.7 & 5.04 & 1.3 & 0.918 & 0.01 / 16.8 \\
Grouping rule & 90.1/90.1 & 63.5 & 16.5 & 41.7 & 65.2 & 4.3 & 4.09 & 0.8 & 0.917 & 0.01 / 18.3 \\
Rolling OR-Tools & 90.1/90.1 & 62.2 & 19.3 & 39.9 & 49.5 & 1.5 & 4.68 & 0.8 & 0.897 & 1.07 / 5018 \\
Flat PPO (attempt 1) & 90.1/90.1 & 64.3 & 16.1 & 38.0 & 55.5 & 2.3 & 3.83 & 0.8 & 0.878 & 12.6 / 25.4 \\
Proposed & 90.1/90.1 & 63.1 & 15.6 & 35.3 & 50.7 & 1.6 & 4.42 & 0.9 & \textbf{0.846} & 10.3 / 25.2 \\
\bottomrule
\end{tabular}%
}
\end{table*}

\begin{figure*}[t]
\centering
\includegraphics[width=\textwidth]{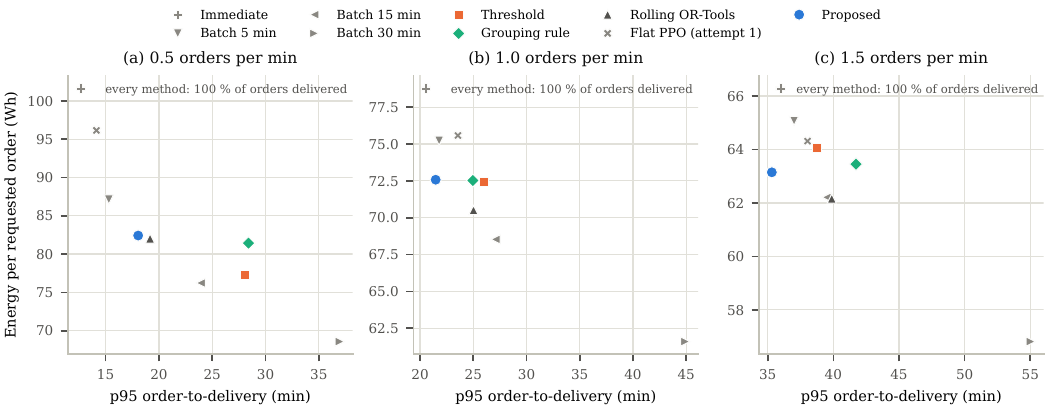}
\caption{Energy per order against the 95th-percentile delivery time (means over \RateEpisodes{} test episodes per rate).}
\label{fig:tradeoff}
\end{figure*}

Fig.~\ref{fig:tradeoff} \rev{compares energy use and service time}. At \rev{none of the three rates did another method shown} use less energy per order and achieve a shorter \rev{P}95 delivery time than the learned policy. \rev{At the two lower rates, immediate dispatch had a shorter P95 delivery time but used substantially more energy. At the highest rate, the learned policy had the shortest P95 delivery time. Longer batching intervals saved energy but increased delivery times. Rolling OR-Tools used less energy per order at all three rates. At \RateHi{} orders/min, for example, it used \WhreqOrC\,Wh per order compared with \WhreqFullC\,Wh for the learned policy. Its mean P95 delivery time and mean episode cost were higher at each rate.}

\subsection{Batching behavior}
Fig.~\ref{fig:timeline}(a) shows \rev{a} preselected episode \rev{in} the mixed district at \RateMid{} \rev{orders/min (}test seed \FigOneSeed, training seed~0). \rev{With one or two orders in the backlog, free drones often made several short wait commitments. Subsequent trips frequently included orders released during those waits.}

\rev{Across the core episodes, the learned policy and the two tuned rules usually waited with one or two orders in the backlog and rarely waited with \ThrN{} or more orders (Fig.}~\ref{fig:timeline}\rev{(b)). The learned policy waited in \WaitShareFullLowSlack\,\% of decisions with at most \LowSlackMin\,min of slack, whereas neither tuned rule waited in this range (Fig.}~\ref{fig:timeline}\rev{(c)).}

\rev{We identified \SpellCount{} sequences of consecutive waits with a median duration of \SpellMin\,min. The subsequent trips carried \SpellParcelsAfter{} parcels on average, compared with \SpellParcelsBefore{} for the first candidate available at the start of each sequence. In \SpellCheaper\,\% of these sequences, the dispatched trip used less energy per parcel than the most energy-efficient candidate initially available. The respective means were \SpellWhAfter{} and \SpellWhBefore\,Wh per parcel. The order sets can differ, so this comparison does not estimate the episode cost of immediate dispatch.} Of the \LateOrders{} late orders \rev{across all training} seeds and core episodes, \LateAvoidable{} (\LateAvoidableShare\,\%) had \rev{appeared} in a candidate \rev{that could still deliver them} on time \rev{when the policy chose to wait. The trace alone cannot determine why the remaining orders were late.}

\begin{table*}[t]
\centering
\caption{Action sets and forced dispatches}
\label{tab:masks}
\scriptsize
\setlength{\tabcolsep}{3pt}
\renewcommand{\arraystretch}{0.95}
\resizebox{\textwidth}{!}{%
\begin{tabular}{@{}lp{0.17\textwidth}p{0.22\textwidth}p{0.245\textwidth}rrr@{}}
\toprule
Method & May wait & May send & Must send when & Dec./ep. & Sent (\%) & Forced (\%) \\
\midrule
Proposed & \WaitA, \WaitB{}, or \WaitC\,s, committed & any of the $\le$\NCand{} candidates & $\ge$\GuardBacklog{} orders queued or least slack $\le$\GuardSlackS\,s (guard) & 54 & 32 & 23 \\
Threshold & \WaitA\,s, committed & candidate 1 & $\ge$5 orders or least slack $\le$7.5\,min; else it must wait & 260 & 5 & 100 \\
Grouping rule & \WaitA\,s, committed & least energy per parcel among on-time candidates & $\ge$4 orders or least slack $\le$10.0\,min; else it must wait & 202 & 9 & 100 \\
Batch 5 min & to the next \IntervalA-min boundary & candidate 1 of the orders released by the last boundary & any such order is queued & 29 & 53 & 100 \\
Immediate & only if no candidate is feasible & candidate 1 & always & 21 & 100 & 100 \\
Rolling OR-Tools & to the next \RhEveryMin-min planning time & its next planned sortie & its plan has a sortie for the drone & 33 & 47 & 100 \\
\bottomrule
\end{tabular}
}
\end{table*}

\rev{Table}~\ref{tab:masks} \rev{summarizes decisions over the core tests, pooling all \MainSeeds{} training seeds for the learned policy. \emph{Dec./ep.}} \rev{denotes the mean} number of decisions per episode, \rev{\emph{Sent}} the share of decisions that \rev{led to} dispatch, and \rev{\emph{Forced}} the share of dispatches \rev{for which the rules excluded} waiting. \rev{For the threshold and grouping rules, the trigger was active at \TrigThr\,\% and \TrigGrp\,\% of decisions, respectively.}

The guard \rev{disabled waiting} at \GuardShare\,\% of \rev{the learned policy's} \GuardDecisions{} decisions. \rev{In order of increasing arrival rate, the corresponding shares were \GuardShareA\,\%, \GuardShareB\,\%, and \GuardShareC\,\%. Among dispatches, the guard was active for \GuardGoShare\,\% overall and \GuardGoShareA\,\%, \GuardGoShareB\,\%, and \GuardGoShareC\,\% by rate.} Of the guarded decisions, \GuardArmBacklog\,\% \rev{met the backlog condition}, and \GuardArmSlack\,\% \rev{met the slack condition. Some met both. In the \SensEpisodes{} reference episodes per rate in the mixed district (Sections}~\ref{sec:hindsight} \rev{and}~\ref{sec:sens}), \rev{removing the mask at the observed decisions would have led the network to wait in \CfWouldWaitN{} of \CfGuarded{} cases (\CfWouldWait\,\%). This local check does not measure the effect of removing the guard for entire episodes.}

\subsection{Demand bursts}
\rev{In} the mixed district at \rev{a mean rate of \RateMid{}} \rev{orders/min}, the learned \rev{policy retained its cost} advantage over \rev{both tuned} rules under bursty demand (Table~\ref{tab:ablation}, lower \rev{panel). Under bursts, the mean cost differences between the learned policy and the threshold and grouping rules were \BrThrBurstD{} and \BrGrpBurstD{}, respectively. Under steady demand, the corresponding differences were \BrThrSteadyD{} and \BrGrpSteadyD{}. Relative to} rolling OR-Tools, the \rev{differences were} \BrOrSteadyD{} under steady demand and \BrOrBurstD{} under bursts. \rev{Both descriptive \AlphaDesc\,\% intervals excluded zero for each comparison.}

\begin{table*}[t]
\centering
\caption{Ablations and burst response}
\label{tab:ablation}
\footnotesize
\setlength{\tabcolsep}{4pt}
\begin{tabular}{@{}lcccc@{}}
\toprule
Ablation & 0.5 per min & 1.0 per min & 1.5 per min & Bursty 1.0 \\
\midrule
No rate history & +0.006 [\ensuremath{-}0.0004, +0.012] & +0.001 [\ensuremath{-}0.007, +0.007] & \ensuremath{-}0.001 [\ensuremath{-}0.008, +0.006] & \ensuremath{-}0.003 [\ensuremath{-}0.016, +0.010] \\
No slack features & +0.004 [\ensuremath{-}0.003, +0.010] & +0.020 [+0.012, +0.027]$^{\dagger}$ & +0.048 [+0.041, +0.054]$^{\dagger}$ & +0.019 [+0.001, +0.036] \\
No wait actions & +0.106 [+0.099, +0.112]$^{\dagger}$ & +0.018 [+0.011, +0.025]$^{\dagger}$ & +0.001 [\ensuremath{-}0.003, +0.006] & +0.015 [+0.001, +0.029]$^{\dagger}$ \\
No anchor (attempt 2) & +0.003 [\ensuremath{-}0.005, +0.010] & \ensuremath{-}0.002 [\ensuremath{-}0.009, +0.005] & \ensuremath{-}0.0002 [\ensuremath{-}0.005, +0.005] & \ensuremath{-}0.001 [\ensuremath{-}0.014, +0.011] \\
\midrule
Burst response & \multicolumn{2}{c}{Steady 1.0 per min} & \multicolumn{2}{c}{Bursty 1.0 per min} \\
\midrule
vs threshold & \multicolumn{2}{c}{\ensuremath{-}0.038 [\ensuremath{-}0.051, \ensuremath{-}0.026]$^{\dagger}$} & \multicolumn{2}{c}{\ensuremath{-}0.042 [\ensuremath{-}0.059, \ensuremath{-}0.025]$^{\dagger}$} \\
vs grouping rule & \multicolumn{2}{c}{\ensuremath{-}0.055 [\ensuremath{-}0.074, \ensuremath{-}0.035]$^{\dagger}$} & \multicolumn{2}{c}{\ensuremath{-}0.044 [\ensuremath{-}0.063, \ensuremath{-}0.025]$^{\dagger}$} \\
vs batch 5 min & \multicolumn{2}{c}{\ensuremath{-}0.078 [\ensuremath{-}0.096, \ensuremath{-}0.061]$^{\dagger}$} & \multicolumn{2}{c}{\ensuremath{-}0.067 [\ensuremath{-}0.088, \ensuremath{-}0.047]$^{\dagger}$} \\
vs rolling OR-Tools & \multicolumn{2}{c}{\ensuremath{-}0.055 [\ensuremath{-}0.070, \ensuremath{-}0.040]$^{\dagger}$} & \multicolumn{2}{c}{\ensuremath{-}0.037 [\ensuremath{-}0.054, \ensuremath{-}0.021]$^{\dagger}$} \\
\bottomrule
\end{tabular}
\end{table*}

\begin{figure*}[t]
\centering
\includegraphics[width=\textwidth]{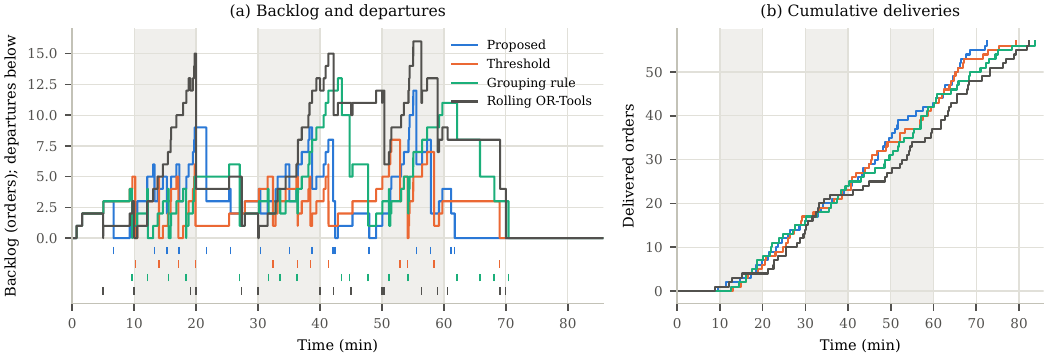}
\caption{\rev{Preselected episode with bursty demand in the} mixed district \rev{(}test seed \FigThreeSeed). \rev{Shading marks} high-rate periods. (a) Backlog and departures, \rev{with ticks indicating departures}. (b) Cumulative deliveries.}
\label{fig:burst}
\end{figure*}

Fig.~\ref{fig:burst} \rev{shows} the preselected episode \rev{with bursty demand} (test seed \FigThreeSeed, \FigThreeOrders{} orders). The backlog rises in each high-rate period, and the learned policy clears it without a long tail. Its backlog peaks at \BurstPeakFull{} orders, \rev{compared with} \BurstPeakGrp{} for the grouping rule and \BurstPeakOr{} for OR-Tools.

\subsection{Arrival rate, \rev{share of urgent orders}, and fleet size}
\begin{figure*}[t]
\centering
\includegraphics[width=\textwidth]{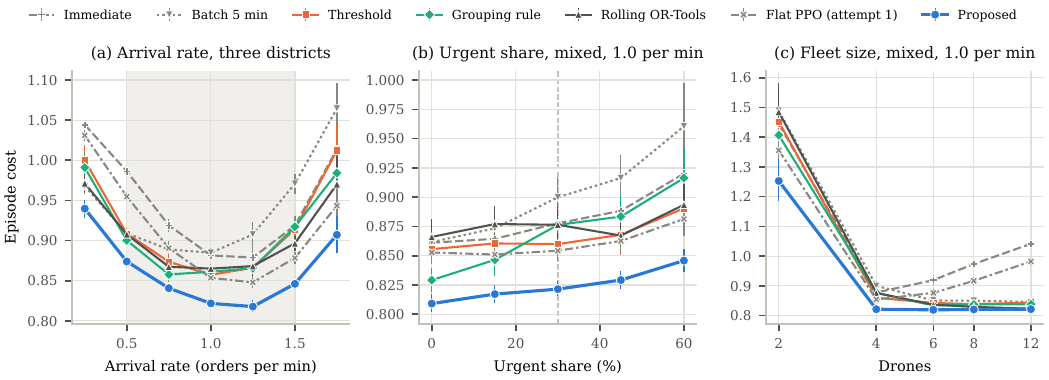}
\caption{Mean episode cost with \rev{separate} \AlphaDesc\,\% intervals \rev{for each method. These intervals describe individual means. (a) Arrival rate across all three districts, with the training range shaded. Panels (b) and (c) vary the share of urgent orders and fleet size, respectively, in the mixed district at \RateMid{} orders/min. Dashed lines mark the training settings}.}
\label{fig:sweeps}
\end{figure*}

Fig.~\ref{fig:sweeps} extends the comparison beyond the core \rev{settings}. The learned policy \rev{had} the lowest mean cost \rev{among} the methods shown at \rev{each} arrival rate \rev{tested} from \SweepRateLo{} to \SweepRateHi{} \rev{orders/min}, including the two rates outside its training range. \rev{It also had the lowest mean cost at every tested share of urgent orders (\UrgentMinPct\,\% to \UrgentMaxPct\,\%) and fleet size (\FleetMin{} to \FleetMax{} drones), although training used only one urgency mix and one fleet size.}

The intervals in the figure \rev{describe individual means} and overlap at some \rev{settings. In paired comparisons using descriptive \AlphaDesc\,\% intervals, the learned policy had a lower cost under the two-interval criterion at \SweepBetterThr{} of the \SweepPoints{} settings compared with the threshold rule, \SweepBetterGrp{} compared with the grouping rule, and \SweepBetterOr{} compared with rolling OR-Tools. The no-wait variant cost at least as much on average as the full policy at all \NoWaitPts{} settings. With \FleetMin{} drones, its mean cost was \NoWaitKTwo{} compared with \FullKTwo{} for the full policy.}

\subsection{Ablations and learning curves}
Table~\ref{tab:ablation} compares each ablation with the full policy \rev{using} training seeds 0--2 \rev{for} both. \rev{Each entry gives the mean paired cost difference and its descriptive \AlphaDesc\,\% bootstrap interval. A dagger marks a difference for which the bootstrap and $t$ intervals both exclude zero in the same direction. In the upper panel, a positive difference means that removing the component increased mean episode cost. In the lower panel, a negative difference favors the full policy over the baseline.}

\begin{figure*}[t]
\centering
\includegraphics[width=\textwidth]{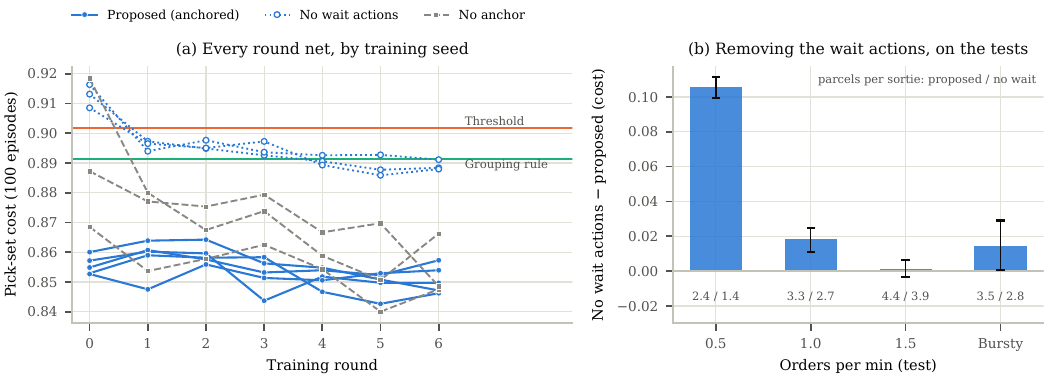}
\caption{(a) \rev{Mean cost on the selection set (pick set) by round and} training seed, with \rev{both tuned} rules for reference. \rev{(b) Test cost of the no-wait variant minus that of the full policy, with \AlphaDesc\,\% intervals. The labels give mean parcels per trip for the full policy and the no-wait variant, respectively.}}
\label{fig:learning}
\end{figure*}

Removing the \rev{option to wait changed mean episode cost by} \NoWaitAD{} at \RateLo{} \rev{orders/min}, \NoWaitBD{} at \RateMid{} \rev{orders/min}, and \NoWaitBurstD{} under bursts. \rev{At \RateHi{} orders/min, the difference of \NoWaitCD{} did not meet the two-interval criterion.} The \rev{no-wait variant carried} fewer parcels per trip (Fig.~\ref{fig:learning}\rev{(}b)). \rev{The benefit of waiting was greatest when orders were sparse.}

\rev{Subtracting the mean cost of the threshold rule from that of the no-wait variant gave differences of \NoWaitThrAD{} at \RateLo{} orders/min, \NoWaitThrBD{} at \RateMid{} orders/min, and \NoWaitThrCD{} at \RateHi{} orders/min. At the highest rate, the difference relative to the grouping rule was \NoWaitGrpCD{}. Both intervals favored the no-wait variant over both rules at the two higher rates. At \RateHi{} orders/min, the bootstrap interval for the difference between the no-wait variant and the full policy was $[\NoWaitCLo,\NoWaitCHi]$. The learner's advantage over the rules persisted at this rate even when waiting was disabled. This finding suggests that trip selection contributed to the gain, although the comparison does not isolate the effect of trip selection at fixed dispatch times.}

Removing the slack features \rev{changed mean cost by} \NoSlackBD{} and \NoSlackCD{} at the two higher rates. \rev{The changes at the lowest rate (\NoSlackAD) and under bursts (\NoSlackBurstD) did not meet the two-interval criterion.} Removing the \rev{recent} arrival-rate \rev{estimate changed mean} cost by at most \NoRateMax, \rev{with no resolved difference. In the unanchored replay variant, the corresponding differences from the full policy were \NoAnchorAD, \NoAnchorBD{}, and \NoAnchorCD{} across the three core rates. Both intervals included} zero at \rev{each} rate and under bursts.

\rev{Fig.}~\ref{fig:learning}\rev{(a) shows the costs used to select a round for each training seed. Mean costs on the selection set ranged from \PickFullLo{} to \PickFullHi{} for the anchored policies, below the corresponding costs of the threshold and grouping rules (\PickRuleThr{} and \PickRuleGrp, respectively). For all \MainSeeds{} seeds, the selected round followed round~0 and reduced mean cost on the selection set relative to round~0 by \RoundGainMin{} to \RoundGainMax. These differences describe selection among \RoundNets{} rounds on the same episodes.} Without the anchor, \rev{one seed had a round-0 cost of} \NaRoundZeroHi, above both rules. \rev{Later rounds brought the best selection-set cost for each unanchored seed to \NaBestHi{} or less. The anchor improved initial performance on the selection set. The test intervals do not establish equivalence between the two policies.}

\subsection{Performance by district and arrival rate}\label{sec:districts}
\begin{figure*}[t]
\centering
\includegraphics[width=\textwidth]{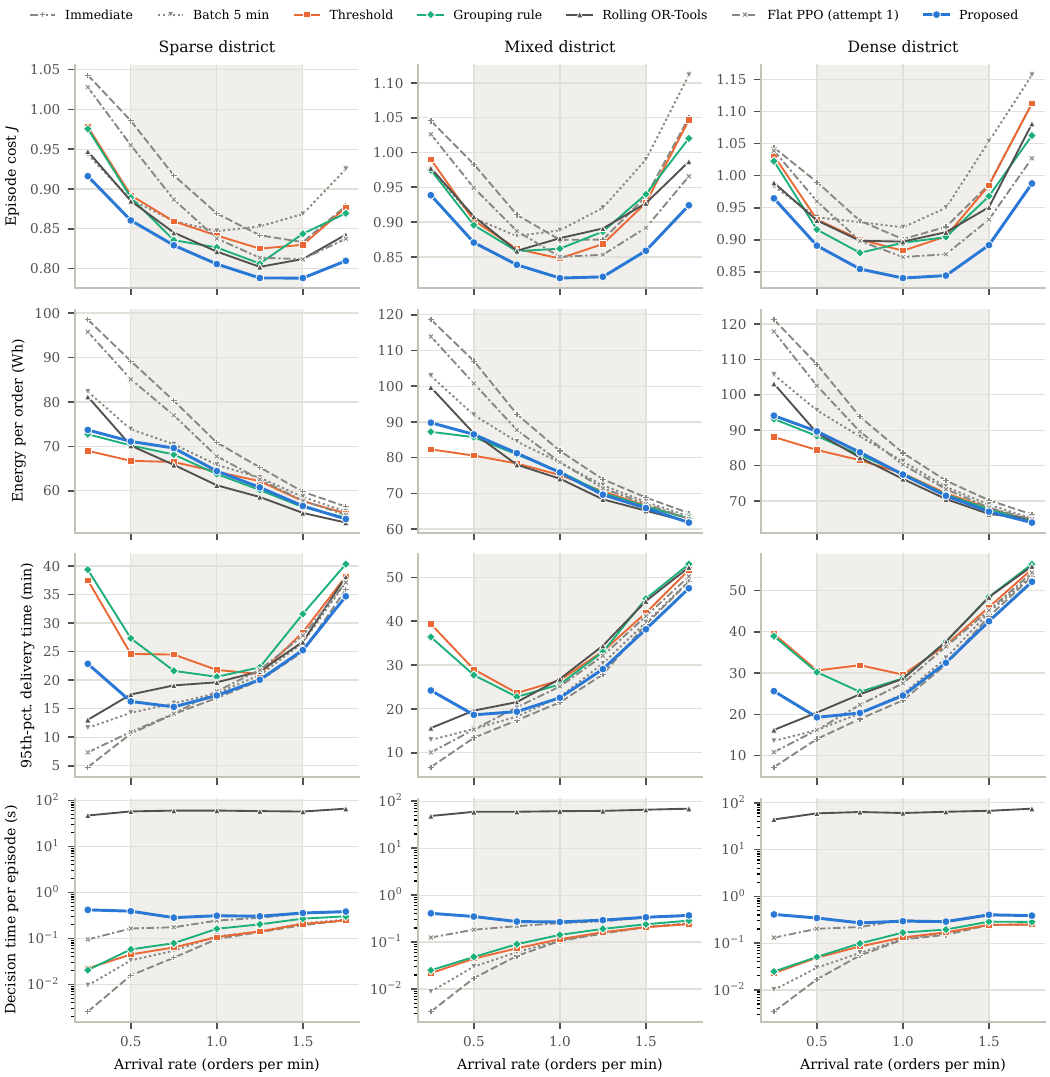}
\caption{Episode cost (EC), energy per order (EPO), 95th-percentile delivery time (P95), and total decision \rev{time} per episode (DT, \rev{logarithmic} scale) by district \rev{and} arrival rate. \rev{Shading indicates the} training range.}
\label{fig:districts}
\end{figure*}

Fig.~\ref{fig:districts} shows \rev{how} the four metrics defined in Section~\ref{sec:metrics} \rev{vary across districts} at the three core \rev{arrival} rates and four \rev{additional rates. Each point is a mean over episodes. Tables}~\ref{tab:main} \rev{and}~\ref{tab:district} \rev{report core means, and Table}~\ref{tab:claims} \rev{gives paired cost differences. Fig.}~\ref{fig:sweeps} \rev{displays separate intervals for each method.}

\emph{Episode cost.} The learned policy \rev{had} the lowest mean episode cost at all \DistPoints{} district--rate \rev{combinations, including rates above and below} the training \rev{range. Each method reached its lowest cost at an intermediate rate. Drones carried fewer parcels per trip at low rates, while queues grew at high rates.} The learned policy \rev{retained its advantage} at both \rev{extremes}.

\rev{\emph{Energy per order.} In each district, energy per order fell as the arrival rate increased and drones carried more parcels per trip.} At the lowest plotted rate (\SweepRateLo{} orders/min), \rev{either} the threshold \rev{rule or the} grouping rule \rev{used} the least energy per order in each district. \rev{Both rules allowed longer waits. At} the highest plotted rate (\SweepRateHi{} orders/min), rolling OR-Tools \rev{used the least energy per order} in the sparse district, \rev{while} the learned policy \rev{used the least} in the mixed and dense \rev{districts}.

At the lowest core rate (\RateLo{} orders/min), the learned \rev{policy achieved a} lower cost \rev{by using} slightly more energy \rev{to shorten delivery times. Averaged across districts, the learned policy used} slightly more energy per order than either \rev{tuned} rule at \RateMid{} orders/min and less at \RateHi{} orders/min (Table~\ref{tab:main}).

\emph{Delivery time.} At the lowest plotted rate (\SweepRateLo{} orders/min), the learned policy's \rev{mean P}95 delivery time \rev{ranged from \DistPNFLowFullLo{} to} \DistPNFLowFullHi\,min \rev{across districts. This range lay between the values for} immediate dispatch (at most \DistPNFLowImmHi\,min) and the threshold rule (at least \DistPNFLowThrLo\,min). \rev{The learned policy had a shorter mean P95 delivery time than the threshold rule at all \DistPNFBelowThr{} district--rate combinations.} At the highest plotted rate (\SweepRateHi{} orders/min), \rev{the learned policy had} the shortest \rev{mean P95 delivery time of the} methods shown in \rev{all} three districts.
\rev{At} the highest core rate (\RateHi{} orders/min), immediate dispatch \rev{had a slightly shorter mean P95 delivery time than the learned policy} in the sparse district (25.0 \rev{versus} 25.3\,min, Table~\ref{tab:district}).

\rev{\emph{Decision time per episode.} The learned policy required \DistDtFullLo{}--\DistDtFullHi\,s per episode for all decisions combined. Total decision time was greatest} at the lowest plotted rate (\SweepRateLo{} orders/min). \rev{At that rate, the policy made} at least \DistDecLo{} decisions per episode, mostly short waits, \rev{compared with} at most \DistDecHi{} at the highest plotted rate (\SweepRateHi{} orders/min). \rev{Median time per decision ranged from} \DistLatLo{} to \DistLatHi\,ms \rev{and increased} with the backlog.

The threshold and grouping rules, batching, and immediate dispatch \rev{required} at most \DistDtSimpleHi\,s per episode. \rev{The tuned rules often chose to wait, which required no candidate generation.} Rolling OR-Tools \rev{required} \DistDtOrLo{}--\DistDtOrHi\,s per episode, at least \DistDtOrRatio{} times as long as the learned policy. \rev{Solver search accounted for} at least \DistOrSolverShare\,\% of that time.

\subsection{Key claims, districts, and episodes}
\begin{figure}[t]
\centering
\includegraphics[width=0.55\columnwidth]{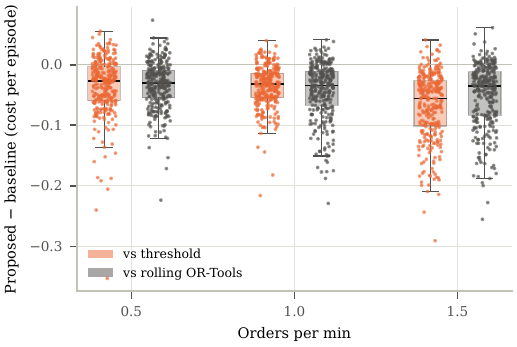}
\caption{\rev{Episode cost of the} learned policy minus \rev{that of} the threshold rule \rev{or} rolling OR-Tools (\RateEpisodes{} paired episodes per rate). \rev{Each dot represents one episode. Boxes span the interquartile range (IQR), and whiskers use the 1.5~IQR rule.}}
\label{fig:episodes}
\end{figure}

Table~\ref{tab:claims} \rev{reports paired cost differences for} the key \rev{comparisons}. Each entry is the learned policy's episode cost minus the baseline's, \rev{averaged} over \RateEpisodes{} episodes per rate, so a negative value favors the learned policy. \rev{For K1--K9, the nominal Bonferroni-adjusted confidence level is \AlphaJoint\,\% per comparison. The} $t$ interval over \MainSeeds{} \rev{training} seeds has four degrees of freedom. \rev{R1--R3 compare the policy with rolling OR-Tools using descriptive \AlphaDesc\,\% intervals. Both adjusted intervals favor the learned policy in each of the nine comparisons K1--K9. The interval endpoint closest to zero is \KJointWorst. Across the \MainSeeds{} training seeds, the mean difference closest to zero for any individual seed is \KWorstSeed. For R1--R3, both descriptive intervals lie below zero at each rate.} The learned policy has the lowest mean cost of the six methods compared in each of the nine district--rate \rev{combinations} (Table~\ref{tab:district} in the Appendix). \rev{In order of increasing arrival rate, the learned policy cost less than the threshold rule in \EpWinThrA\,\%, \EpWinThrB\,\%, and \EpWinThrC\,\% of episodes and less than OR-Tools in \EpWinOrA\,\%, \EpWinOrB\,\%, and \EpWinOrC\,\% of episodes (Fig.}~\ref{fig:episodes}).

\begin{table}[t]
\centering
\caption{Key claims and the OR-Tools comparison}
\label{tab:claims}
\footnotesize
\setlength{\tabcolsep}{3pt}
\begin{tabular}{@{}llrrcc@{}}
\toprule
 & Rate & Baseline & Diff. & Seed + instance & $t$ over seeds \\
\midrule
K1 & 0.5 & Threshold & \ensuremath{-}0.035 & [\ensuremath{-}0.044, \ensuremath{-}0.026] & [\ensuremath{-}0.044, \ensuremath{-}0.025] \\
K2 & 1.0 & Threshold & \ensuremath{-}0.036 & [\ensuremath{-}0.043, \ensuremath{-}0.027] & [\ensuremath{-}0.048, \ensuremath{-}0.023] \\
K3 & 1.5 & Threshold & \ensuremath{-}0.068 & [\ensuremath{-}0.078, \ensuremath{-}0.058] & [\ensuremath{-}0.077, \ensuremath{-}0.059] \\
K4 & 0.5 & Batch 5 min & \ensuremath{-}0.035 & [\ensuremath{-}0.042, \ensuremath{-}0.028] & [\ensuremath{-}0.044, \ensuremath{-}0.026] \\
K5 & 1.0 & Batch 5 min & \ensuremath{-}0.063 & [\ensuremath{-}0.071, \ensuremath{-}0.054] & [\ensuremath{-}0.075, \ensuremath{-}0.051] \\
K6 & 1.5 & Batch 5 min & \ensuremath{-}0.125 & [\ensuremath{-}0.136, \ensuremath{-}0.113] & [\ensuremath{-}0.133, \ensuremath{-}0.116] \\
K7 & 0.5 & Grouping & \ensuremath{-}0.026 & [\ensuremath{-}0.033, \ensuremath{-}0.019] & [\ensuremath{-}0.036, \ensuremath{-}0.017] \\
K8 & 1.0 & Grouping & \ensuremath{-}0.039 & [\ensuremath{-}0.048, \ensuremath{-}0.030] & [\ensuremath{-}0.051, \ensuremath{-}0.027] \\
K9 & 1.5 & Grouping & \ensuremath{-}0.071 & [\ensuremath{-}0.079, \ensuremath{-}0.063] & [\ensuremath{-}0.080, \ensuremath{-}0.062] \\
\midrule
R1 & 0.5 & OR-Tools & \ensuremath{-}0.034 & [\ensuremath{-}0.039, \ensuremath{-}0.028] & [\ensuremath{-}0.038, \ensuremath{-}0.029] \\
R2 & 1.0 & OR-Tools & \ensuremath{-}0.043 & [\ensuremath{-}0.050, \ensuremath{-}0.037] & [\ensuremath{-}0.049, \ensuremath{-}0.037] \\
R3 & 1.5 & OR-Tools & \ensuremath{-}0.050 & [\ensuremath{-}0.057, \ensuremath{-}0.044] & [\ensuremath{-}0.055, \ensuremath{-}0.046] \\
\bottomrule
\end{tabular}
\end{table}

\subsection{\rev{Hindsight comparison and computation time}}\label{sec:hindsight}
\rev{In the mixed district, the mean costs of the hindsight reference were \HindCostA, \HindCostB{}, and \HindCostC{} in order of increasing arrival rate. The corresponding costs were} \HindFullA, \HindFullB{}, and \HindFullC{} for the learned policy and \HindThrA, \HindThrB{}, and \HindThrC{} for the threshold rule on the same episodes. \rev{Relative to the threshold rule, the learned policy closed \HindShareA\,\%, \HindShareB\,\%, and \HindShareC\,\% of the observed gap to this hindsight reference. The reference evaluates a particular replay strategy and provides no estimate of the optimal cost.}

\rev{At \RateMid{} orders/min, the median and 95th percentile of the learned policy's decision time were \LatFull{} and \LatFullP\,ms on one thread (Table}~\ref{tab:main}). \rev{Rolling OR-Tools averaged \DecPerEpOr{} decisions per episode (Table}~\ref{tab:masks}), \rev{including \OrCalls{} planning calls. The reported mean duration of a planning call was \OrCallS\,s, corresponding to about \OrPlanMin\,min of planning per episode. For comparisons of computational demand, we use total decision time per episode.}

\subsection{Comparator sensitivity}\label{sec:sens}
Table~\ref{tab:sens} \rev{compares planner configurations} on the first \SensEpisodes{} mixed-district test episodes per rate. \rev{We varied the rolling planner's search budget while holding its replanning interval fixed at \RhEveryMin\,min. The event-driven variant also changes how the search budget and trips are allocated, so the comparison cannot isolate the effect of replanning frequency.} To \rev{compare computation times, we reran all methods in a single} session on the computer \rev{used for} the main \rev{experiments} (\SensCpu, four worker processes). The learned policies reproduced their original costs in \RerunEqual{} of \RerunTotal{} episodes, and the rules did so in all episodes. \rev{With \RhSolverS\,s of search per call, the mean costs of rolling} OR-Tools \rev{were} \SensOrFiveJA, \SensOrFiveJB{}, and \SensOrFiveJC{} at the three rates, \rev{compared with} \SensOmenOrA, \SensOmenOrB{}, and \SensOmenOrC{} in the main runs. \rev{Because the solver uses} a wall-clock time \rev{limit}, its plans \rev{can} vary with the \rev{workload on the machine}. Other programs used \SensLoad{} processor cores on average during the solver runs.

\rev{The threshold and grouping rules respond to the same event types as the learned policy. We reran rolling} OR-Tools \rev{with limits of} \RhSolverS{} and 30\,s per call. \rev{\emph{Event OR-Tools} uses the same event types as the learned policy and replans whenever at least one order has arrived since the last plan.} The \rev{available} drone flies its next planned trip. \rev{If} it has \rev{no assigned trip, it takes} the next trip planned for a drone that is \rev{still unavailable}.

\rev{The event-driven solver has a budget of} \EvBudget\,s per episode, close to \rev{the total for} rolling OR-Tools at \RhSolverS\,s per call. \rev{Each call receives the remaining budget divided by the expected number of remaining order releases, subject to limits of \EvMin{} and \EvMax\,s.} In the table, $\Delta J$ is the learned policy's cost minus the \rev{comparator's cost}, with a paired 95\,\% interval. \rev{Computation time} is the \rev{total wall-clock time spent on} decisions in one episode, \rev{including solver calls}.

\begin{table*}[t]
\centering
\caption{Comparator sensitivity}
\label{tab:sens}
\scriptsize
\setlength{\tabcolsep}{3pt}
\renewcommand{\arraystretch}{0.95}
\resizebox{\textwidth}{!}{%
\begin{tabular}{@{}clllrrrrrr@{}}
\toprule
Rate & Method & Acts at & Limit & $J$ & $\Delta J$ [95\,\%] & Mean wait (min) & Late (\%) & Wh/order & Compute/episode (s) \\
\midrule
0.5 & Threshold rule & events & -- & 0.904 & \ensuremath{-}0.039 [\ensuremath{-}0.069, \ensuremath{-}0.010] & 13.6 & 1.2 & 79.0 & 0.02 \\
 & Grouping rule & events & -- & 0.893 & \ensuremath{-}0.028 [\ensuremath{-}0.042, \ensuremath{-}0.014] & 11.5 & 0.2 & 84.3 & 0.03 \\
 & Rolling OR-Tools & \RhEveryMin\,min & 5\,s & 0.900 & \ensuremath{-}0.034 [\ensuremath{-}0.046, \ensuremath{-}0.021] & 11.7 & 0.0 & 85.1 & 59.5 \\
 & Rolling OR-Tools & \RhEveryMin\,min & 30\,s & 0.900 & \ensuremath{-}0.034 [\ensuremath{-}0.047, \ensuremath{-}0.021] & 11.7 & 0.0 & 85.1 & 357 \\
 & Event OR-Tools & events & $\le$\EvBudget\,s/ep. & 0.966 & \ensuremath{-}0.100 [\ensuremath{-}0.120, \ensuremath{-}0.081] & 6.3 & 0.0 & 103.7 & 52.7 \\
 & Proposed & events & -- & \textbf{0.866} & -- & 9.6 & 0.0 & 84.9 & 0.20 \\
\addlinespace
1.0 & Threshold rule & events & -- & 0.850 & \ensuremath{-}0.027 [\ensuremath{-}0.040, \ensuremath{-}0.014] & 13.7 & 0.5 & 74.3 & 0.06 \\
 & Grouping rule & events & -- & 0.859 & \ensuremath{-}0.035 [\ensuremath{-}0.060, \ensuremath{-}0.013] & 12.3 & 1.9 & 74.6 & 0.07 \\
 & Rolling OR-Tools & \RhEveryMin\,min & 5\,s & 0.895 & \ensuremath{-}0.071 [\ensuremath{-}0.093, \ensuremath{-}0.052] & 15.3 & 1.4 & 74.3 & 61.3 \\
 & Rolling OR-Tools & \RhEveryMin\,min & 30\,s & 0.896 & \ensuremath{-}0.072 [\ensuremath{-}0.098, \ensuremath{-}0.049] & 15.5 & 1.3 & 74.2 & 368 \\
 & Event OR-Tools & events & $\le$\EvBudget\,s/ep. & 0.876 & \ensuremath{-}0.053 [\ensuremath{-}0.075, \ensuremath{-}0.033] & 12.1 & 0.9 & 79.4 & 36.7 \\
 & Proposed & events & -- & \textbf{0.823} & -- & 11.8 & 0.3 & 75.2 & 0.13 \\
\addlinespace
1.5 & Threshold rule & events & -- & 0.954 & \ensuremath{-}0.083 [\ensuremath{-}0.103, \ensuremath{-}0.061] & 18.2 & 5.1 & 66.2 & 0.11 \\
 & Grouping rule & events & -- & 0.942 & \ensuremath{-}0.071 [\ensuremath{-}0.092, \ensuremath{-}0.054] & 17.4 & 5.3 & 65.9 & 0.13 \\
 & Rolling OR-Tools & \RhEveryMin\,min & 5\,s & 0.929 & \ensuremath{-}0.058 [\ensuremath{-}0.087, \ensuremath{-}0.031] & 20.9 & 2.1 & 65.1 & 67.4 \\
 & Rolling OR-Tools & \RhEveryMin\,min & 30\,s & 0.921 & \ensuremath{-}0.051 [\ensuremath{-}0.077, \ensuremath{-}0.026] & 20.7 & 2.1 & 64.6 & 398 \\
 & Event OR-Tools & events & $\le$\EvBudget\,s/ep. & 0.914 & \ensuremath{-}0.043 [\ensuremath{-}0.061, \ensuremath{-}0.026] & 19.2 & 1.8 & 67.5 & 30.4 \\
 & Proposed & events & -- & \textbf{0.871} & -- & 16.9 & 2.3 & 65.7 & 0.17 \\
\bottomrule
\end{tabular}}
\end{table*}

\rev{Increasing the time limit to 30\,s per call raised computation time approximately sixfold. At the three arrival rates, mean costs for} rolling OR-Tools \rev{were} \SensOrThirtyJA, \SensOrThirtyJB{}, and \SensOrThirtyJC{}, \rev{each} within 0.01 of its \rev{value} at \RhSolverS\,s \rev{per call}. The learned policy \rev{had} the lowest mean cost at \rev{each} rate. \rev{Its paired intervals against rolling OR-Tools excluded zero at both time limits and all three rates on these \SensEpisodes{} episodes per rate.}

Event OR-Tools \rev{cost} more than rolling OR-Tools at the lowest rate and less at the two higher rates. \rev{Its mean cost exceeded that of the learned policy at all three rates, with each paired interval excluding zero. At the lowest rate, mean delivery time was \SensWaitOrEventA\,min for event-based replanning and \SensWaitOrFiveA\,min for rolling replanning. The corresponding energy use was \SensWhOrEventA{} and \SensWhOrFiveA\,Wh per order.}

OR-Tools minimizes energy over the orders it has \rev{received} and has no \rev{explicit action to wait} for more orders. \rev{In the rolling implementation, orders can accumulate during the \RhEveryMin{}-minute replanning interval. At the two higher rates, orders accumulated quickly, and event-driven replanning cost less than replanning every \RhEveryMin\,min. The rolling planner constructs} its own routes, \rev{acts} only at planning times, and minimizes energy \rev{subject to} soft deadlines. \rev{Because its objective differs from $J$ and the methods also differ in route construction and decision frequency, the comparison cannot isolate the effect of dispatch timing.}

\rev{Across the settings in Table}~\ref{tab:sens}, \rev{mean decision time per episode was at most \SensFullCompMax\,s for the learned policy and \SensRuleCompMax\,s for the tuned rules. The three OR-Tools variants required \SensOrCompMin{}--\SensOrCompMax\,s per episode, at least \SensOrRatioMin{} times as long as the learned policy.} The one-\rev{time training stage took} \TrainHoursAll\,h.

\section{Discussion and Conclusion}
\label{sec:conclusion}
We first \rev{describe} how the three \rev{designs were} evaluated. \rev{We then discuss the observed trade-off between service and energy use, the limits of the simulation, and the differences between the prototype and the Dammam study.}

\subsection{The three evaluated \rev{designs}}\label{sec:attempts}
Table~\ref{tab:attempts} lists the three designs \rev{(attempts~1--3)} evaluated under the \rev{prespecified} success criterion in the prototype setting (Section~\ref{sec:prereg}). \rev{Each design used distinct test seeds. The} rate columns give each design's \rev{mean} cost minus the threshold rule's \rev{mean cost. The K1--K6 column counts the primary comparisons that favored the learner and those that favored its comparators.}

The first design \rev{used} flat masked PPO \rev{initialized with} random weights, \rev{as specified in the original protocol. It cost more than} the threshold rule at the lowest rate. \rev{One primary comparison favored the learner and two favored its comparators. The test results for this design informed the second design, which combined a two-level policy with replay-based training followed by PPO.}

\rev{For one of the second design's three training seeds, the policy waited too long in every round on the selection set. The three-seed $t$ intervals left all primary comparisons unresolved. At the lowest test rate, the mean cost difference for that seed relative to the threshold rule was \AttTwoSeedOneA{}. Across the reported follow-up runs, PPO improved mean cost by at most \PpoBestGain{} relative to the best preceding replay round. In \PpoLastWorse{} of \PpoRuns{} runs, the final PPO policy had a higher cost than that round.}

The third design \rev{anchors} the first round \rev{to the grouping rule, omits} PPO, and uses \MainSeeds{} training seeds. \rev{We specified this design using pilot runs} on training points and the second design's \rev{selection results before inspecting} any of \rev{its} test results. \rev{The six primary comparisons, success criterion, and two-interval decision rule remained unchanged across all three designs. Each district had a single set of held-out delivery points. The designs shared those points but used different orders. No design choice relied on results for individual points.}

In the rerun reported in Section~\ref{sec:results}, \rev{we trained two comparators from the earlier designs, namely} flat PPO \rev{and the unanchored replay variant. Under} the protocol's extension rule, \rev{flat PPO reached} its cap of $10^{6}$ decisions per run. \rev{At that point,} \FlatUnstable{} of \rev{the} three runs was still unstable.

\begin{table*}[t]
\centering
\caption{The three attempts (prototype setting)}
\label{tab:attempts}
\scriptsize
\setlength{\tabcolsep}{3pt}
\renewcommand{\arraystretch}{0.95}
\resizebox{\textwidth}{!}{%
\begin{tabular}{@{}lp{0.42\textwidth}lrrrcc@{}}
\toprule
Attempt & Design & Core test seeds & 0.5 & 1.0 & 1.5 & K1--K6 for / against & Gate \\
\midrule
1 & Flat masked PPO from random weights; 3 seeds; up to $10^{6}$ decisions; sampled at test & 0--99 & +0.067 & +0.008 & \ensuremath{-}0.010 & 1 / 2 & failed \\
2 & Two-level policy, replayed decisions (round 0 and 6 small rounds), then PPO; 3 seeds & 5000--5099 & +0.039 & \ensuremath{-}0.002 & \ensuremath{-}0.023 & 0 / 0 & failed \\
3 & As attempt 2 with round 0 anchored to the rule; no PPO; 5 seeds & 6000--6099 & \ensuremath{-}0.032 & \ensuremath{-}0.036 & \ensuremath{-}0.046 & 6 / 0 & passed \\
\bottomrule
\end{tabular}
}
\end{table*}

\subsection{What the results mean}

\rev{Across the three simulated districts, the learned policy had a lower mean episode cost than fixed-interval batching and both tuned rules at each core arrival rate. At \RateLo{} orders/min, the learned policy delivered orders sooner than the threshold rule but used more energy per order. At \RateHi{} orders/min, both mean delivery time and energy per order were lower. The benefit of allowing the policy to wait was greatest under light demand. Under heavy demand, the no-wait variant retained an advantage over both tuned rules, suggesting that trip selection also contributed. Rolling OR-Tools used less energy per order at each core rate but had a higher mean episode cost. The comparisons with OR-Tools, including the burst experiment, are descriptive.}

\rev{The learned policy uses a deterministic route generator and makes both timing and trip-selection decisions in milliseconds on the test hardware. All methods delivered every requested order in the core experiments. The learned policy also had the lowest mean cost among the methods shown at the tested fleet sizes and urgency levels. How these results translate to another depot will depend on its demand, fleet constraints, and the relative value it assigns to energy use and delivery time.}

\rev{The experiments assume a homogeneous fleet under centralized control. Each episode uses one fixed weather class derived from hourly airport observations. We calibrated the energy model to two hover durations. Field measurements would be needed to assess flight energy estimates and the effects of gusts and forecast errors.}

\rev{The simulator incorporates a flight ceiling, a minimum visibility, a minimum vertical clearance below clouds, and a restriction on night flights based on the Open-category rules. The screening distance from mapped aviation features and the exclusions for precipitation, storms, and dust are study assumptions. We assume that the operator holds} Specific-category authorization \rev{to fly} beyond visual line of sight, over populated areas, and with several aircraft under one pilot. \rev{Its} conditions could differ from \rev{the modeled} limits. \rev{The simulator omits horizontal cloud clearance}, controlled airspace, \rev{restrictions on flights} over people and crowds, Remote ID \rev{requirements}, and prohibited or restricted areas other than mapped military areas.

The guard \rev{disabled waiting for} \GuardGoShare\,\% of \rev{all} dispatches. \rev{At \RateHi{} orders/min, it was active for \GuardGoShareC\,\% of dispatches. This rate accounted for \GuardAtHi\,\% of all guarded dispatches. In the reference sample}, the network would have waited at only \CfWouldWaitN{} of \CfGuarded{} \rev{guarded decisions if waiting had been available. The guard therefore restricted the action set more often than it changed the network's immediate choice in the sample. The selected} later rounds \rev{reduced mean cost relative to} round~0 by \RoundGainMin{} to \RoundGainMax{} on the \rev{selection} set. \rev{We detected no difference in test cost when we removed the anchor or the arrival-rate input.}

The comparison includes a grouping rule and a regime-tuned threshold rule. Development effort differed across methods. We evaluated three learned designs with pilot runs on training points and used one grid search per rule. The resulting comparison concerns the tested rules and their tuning ranges. On the reference episodes, \rev{increasing the OR-Tools time limit to} 30\,s \rev{per call changed its mean} cost by less than 0.01, and an event-driven variant cost more than the learned policy (Section~\ref{sec:sens}). However, we did not test planners with explicit wait decisions or stochastic look-ahead.

The three \rev{prototype} designs used distinct test seeds (Section~\ref{sec:attempts}). Results from the first test informed the second design. \rev{Pilot runs on training points and the second design's selection results informed the third design before the second design's test results were inspected.}

\rev{Across the three rates, the learned policy closed between \HindShareB\,\% and \HindShareC\,\% of the observed cost gap between the threshold rule and the hindsight reference. The} smallest share \rev{occurred} at \RateMid{} orders/min.

\subsection{Relation to the prototype study}\label{sec:proto}
The prototype setting of Section~\ref{sec:prereg} \rev{also favored} the learned policy \rev{in all nine comparisons. Mean cost reductions ranged from \ProtoKMinGain{} to \ProtoKMaxGain{} in the prototype and from \KMinGain{} to \KMaxGain{} here. In} the prototype, \ProtoPickedRoundZero{} of the \MainSeeds{} runs \rev{selected round~0, and unanchored} runs cost \ProtoNoAnchorLo{} to \ProtoNoAnchorHi{} more. \rev{In Dammam, each seed selected a later round, and the test intervals for the anchor ablation included zero. At \RateMid{} orders/min}, the prototype policy used \ProtoWhDiffMid\,Wh \rev{less} per order than the threshold rule, whereas \rev{the Dammam policy used} \WhLevelMid\,Wh more. \rev{When we removed the mask at the guarded decisions examined, the prototype network would have waited in \ProtoCfWouldWait\,\% of cases and the Dammam network in \CfWouldWait\,\%. The districts, aircraft model, and wind assumptions changed together, so these comparisons cannot attribute the differences to any one change.}

\section*{CRediT authorship contribution statement}
\noindent\textbf{Ibrahim Althamary:} Conceptualization, Methodology, Software, Visualization, Investigation, Writing -- original draft, Writing -- review \& editing.\par
\smallskip
\noindent\textbf{Yunes Alqudsi:} Conceptualization, Methodology, Validation, Formal analysis, Writing -- original draft, Writing -- review \& editing.\par
\smallskip
\noindent\textbf{Talal Alkharobi:} Methodology, Resources, \rev{Supervision}, Writing -- review \& editing.\par
\smallskip
\noindent\textbf{Gamil Ahmed:} Conceptualization, Methodology, Validation, Formal analysis, Writing -- original draft, Writing -- review \& editing.

\section*{Declaration of competing interest}
The authors declare that they have no known competing financial interests or personal relationships that could have appeared to influence the work reported in this paper.

\section*{\rev{Declaration of generative AI use}}
\rev{During the preparation of this work, the authors used Claude (Anthropic) to improve the writing and check whether the numbers in the text matched the results. After using this tool, the authors reviewed and edited the content as needed and take full responsibility for the content of the publication.}

\section*{\rev{Funding}}
This research \rev{received no} specific grant from funding agencies in the public, commercial, or not-for-profit sectors.

\section*{Data availability}
Hourly meteorological observations (METARs) for King Fahd International Airport \rev{in Dammam (\RwStation}) are publicly available from the Iowa Environmental Mesonet archive~\rev{\citep{iem_asos}. We obtained} building footprints from Overture Maps. The simulation configuration, benchmark instances, and source code are available from the corresponding author upon reasonable request.

% \clearpage
\appendix
\section{\rev{Results by district}}
\rev{Table}~\ref{tab:district} \rev{reports the main comparison for each district, with \CoreEpisodes{} test episodes per cell.}

\begin{table*}[t]
\centering
\caption{Main comparison by district}
\label{tab:district}
\footnotesize
\setlength{\tabcolsep}{3.5pt}
\begin{tabular}{@{}llrrrrrrrrrrrr@{}}
\toprule
 & & \multicolumn{4}{c}{0.5 per min} & \multicolumn{4}{c}{1.0 per min} & \multicolumn{4}{c}{1.5 per min} \\
\cmidrule(lr){3-6}\cmidrule(lr){7-10}\cmidrule(lr){11-14}
District & Method & Wh/req. & p95 & Late \% & Cost & Wh/req. & p95 & Late \% & Cost & Wh/req. & p95 & Late \% & Cost \\
\midrule
Sparse & Immediate & 89.2 & 10.6 & 0.0 & 0.986 & 70.9 & 16.9 & 0.2 & 0.869 & 59.8 & 25.0 & 0.7 & 0.833 \\
 & Batch 5 min & 73.8 & 14.3 & 0.0 & 0.887 & 65.8 & 17.7 & 0.1 & 0.847 & 58.6 & 26.6 & 1.4 & 0.869 \\
 & Threshold & 66.8 & 24.6 & 0.3 & 0.892 & 64.3 & 21.8 & 0.1 & 0.841 & 57.7 & 28.4 & 0.8 & 0.830 \\
 & Grouping rule & 70.2 & 27.3 & 0.0 & 0.889 & 63.8 & 20.6 & 0.7 & 0.826 & 56.3 & 31.6 & 2.6 & 0.844 \\
 & Rolling OR-Tools & 70.2 & 17.5 & 0.0 & 0.885 & 61.2 & 19.6 & 0.2 & 0.821 & 55.0 & 26.7 & 0.4 & 0.812 \\
 & Proposed & 71.1 & 16.3 & 0.0 & \textbf{0.860} & 64.5 & 17.3 & 0.0 & \textbf{0.806} & 56.6 & 25.3 & 0.3 & \textbf{0.788} \\
\addlinespace
Mixed & Immediate & 107.1 & 13.4 & 0.0 & 0.983 & 81.9 & 21.5 & 0.5 & 0.874 & 68.8 & 39.3 & 4.2 & 0.937 \\
 & Batch 5 min & 91.9 & 15.4 & 0.1 & 0.906 & 78.6 & 22.7 & 1.1 & 0.888 & 67.6 & 39.7 & 6.0 & 0.990 \\
 & Threshold & 80.6 & 29.0 & 0.5 & 0.902 & 75.1 & 26.5 & 0.6 & 0.848 & 66.5 & 41.9 & 4.2 & 0.928 \\
 & Grouping rule & 85.7 & 27.7 & 0.1 & 0.896 & 76.1 & 25.6 & 1.7 & 0.862 & 66.3 & 45.1 & 5.2 & 0.940 \\
 & Rolling OR-Tools & 86.7 & 19.6 & 0.2 & 0.908 & 74.1 & 26.8 & 1.2 & 0.877 & 65.2 & 44.6 & 2.2 & 0.927 \\
 & Proposed & 86.5 & 18.6 & 0.0 & \textbf{0.871} & 75.8 & 22.5 & 0.2 & \textbf{0.820} & 65.9 & 38.2 & 2.0 & \textbf{0.859} \\
\addlinespace
Dense & Immediate & 108.6 & 14.0 & 0.1 & 0.990 & 83.6 & 23.4 & 0.9 & 0.901 & 70.2 & 43.7 & 5.2 & 0.986 \\
 & Batch 5 min & 95.6 & 16.2 & 0.1 & 0.935 & 81.2 & 24.9 & 1.2 & 0.919 & 69.0 & 44.7 & 7.6 & 1.054 \\
 & Threshold & 84.4 & 30.6 & 0.3 & 0.931 & 77.8 & 29.6 & 0.9 & 0.883 & 67.9 & 45.9 & 5.5 & 0.985 \\
 & Grouping rule & 88.3 & 30.2 & 0.1 & 0.916 & 77.7 & 28.7 & 2.4 & 0.895 & 67.7 & 48.4 & 5.3 & 0.968 \\
 & Rolling OR-Tools & 89.2 & 20.4 & 0.4 & 0.930 & 76.2 & 28.6 & 1.0 & 0.897 & 66.3 & 48.4 & 2.1 & 0.951 \\
 & Proposed & 89.7 & 19.3 & 0.0 & \textbf{0.891} & 77.4 & 24.5 & 0.3 & \textbf{0.840} & 67.0 & 42.5 & 2.5 & \textbf{0.892} \\
\bottomrule
\end{tabular}
\end{table*}

\FloatBarrier
\bibliographystyle{elsarticle-harv}
\bibliography{ref}

\end{document}